\documentclass{article}

\usepackage{microtype}
\usepackage{graphicx}
\usepackage{subcaption}
\usepackage{booktabs} 

\usepackage{hyperref}

\usepackage[preprint]{icml2027}

\usepackage{amsmath}
\usepackage{amssymb}
\usepackage{mathtools}
\usepackage{amsthm}

\usepackage[capitalize,noabbrev]{cleveref}

\theoremstyle{plain}

\theoremstyle{definition}

\theoremstyle{remark}

\usepackage[textsize=tiny]{todonotes}

\usepackage{array}
\usepackage{longtable}

\icmltitlerunning{Platonic Retrieval: Decoding Speech and Video From fMRI}

\begin{document}

\twocolumn[
  \icmltitle{Platonic Retrieval: Decoding Speech and Video From fMRI Through \\
    the Shared Similarity Structure of Pretrained Encoders}

  \begin{icmlauthorlist}
    \icmlauthor{Giovanni Marraffini}{inria,sigmanova}
    \icmlauthor{Victoria Shevchenko}{sigmanova}
    \icmlauthor{Trinidad Borrell}{icm}
    \icmlauthor{Demian Wassermann}{inria}
  \end{icmlauthorlist}

  \icmlaffiliation{inria}{Inria Saclay \^Ile-de-France, CEA, Universit\'e Paris-Saclay, Palaiseau, France}
  \icmlaffiliation{sigmanova}{Sigma Nova}
  \icmlaffiliation{icm}{Paris Brain Institute (ICM), Sorbonne Universit\'e, INSERM, CNRS, Piti\'e-Salp\^etri\`ere Hospital, Paris, France}

  \icmlcorrespondingauthor{Giovanni Marraffini}{giovanni.marraffini@gmail.com}

  \icmlkeywords{Brain Decoding, fMRI, Retrieval, Pretrained Models, Representational Alignment}

  \vskip 0.3in
]


\printAffiliationsAndNotice{}  

\begin{abstract}
Large pretrained models have been posited to construct a universal representation of concepts, akin to a map: an idea that several analyses support; brain models, still in a low-data regime, are far from the same feat. Nevertheless, just as a country, a language or a dish has its place on the world map, so does the stimulus that elicits a brain state on the map of concepts. In this work, we ask if the similarity between brain activity and the inner representations of pretrained models is enough to identify the stimuli underpinning brain states. Inspired by the Platonic Representation Hypothesis, we introduce EIDOS: a brain decoder that cross-modally links representations in a closed form, leveraging concept similarity with pretrained models. EIDOS reaches about 80\,\% top-10 accuracy at identifying heard speech segments from fMRI on two datasets, against the current best of 43\,\%; it also outperforms the best published method at matching fMRI and silent video in both directions on a standard benchmark, and matches the best published speech decoder with a fraction of its training data. These gains are in line with the Platonic Representation Hypothesis and suggest that pretrained encoders, with a universal map of concepts ready to use, can advance machine learning for brain science without waiting for brain datasets of comparable scale. The code and the stored runs are available at \url{https://anonymous.4open.science/r/platonic-retrieval/}.
\end{abstract}

\begin{figure*}[t!]
  \vskip 0.2in
  \begin{center}
    \centerline{\includegraphics[width=\textwidth]{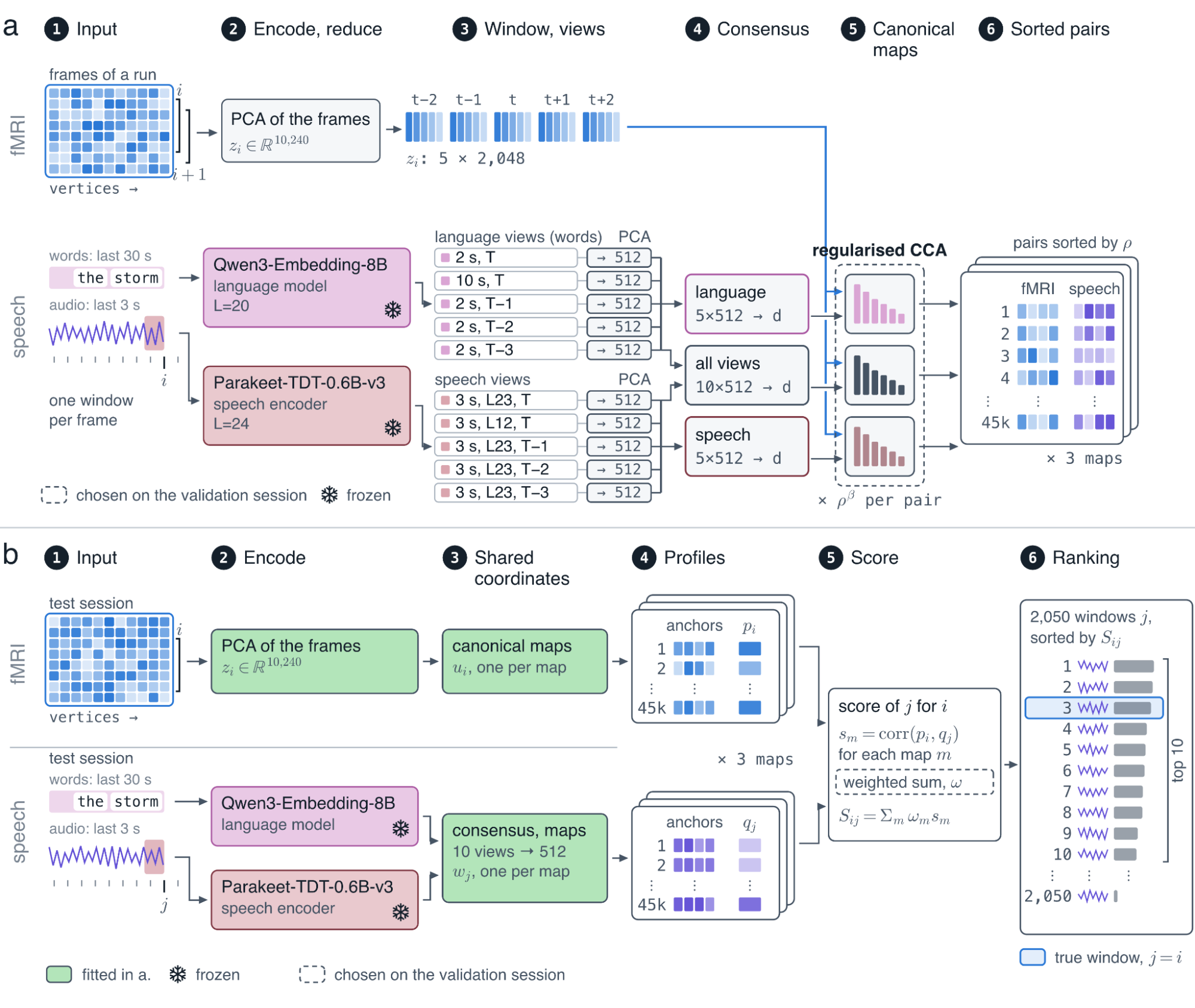}}
    \caption{EIDOS identifies heard speech from fMRI by retrieval: a test window and a candidate match when they resemble the same training windows (anchors). \textbf{(a) Fitting on the training sessions, separately for each participant.} PCA-reduced fMRI (five frames, each reduced over space from 20,484 vertices to 2,048 components) and three consensuses of frozen speech and language model features (language, speech, all views) built from ten views (five per model; $L$ is the model layer, $T$ the current window and $T-1$ to $T-3$ the preceding ones) are mapped into shared coordinates by regularised CCA. The resulting pairs of directions are sorted by their weighted canonical correlation. \textbf{(b) Retrieval on the test session.} The test fMRI and each candidate are projected with these maps and described by their similarities to all anchors (about 45,000 training windows), giving the profiles $p_i$ and $q_j$. The correlation between these two profiles, hub-corrected and combined over the three maps, ranks the roughly 2,050 candidates. In the example, the true window (blue outline) is ranked third, within the top 10. Snowflakes mark frozen models, dashed outlines choices made on the validation session, and green boxes components fitted in (a). The hub correction is not drawn.}
    \label{fig:1}
  \end{center}
\end{figure*}

\section{Introduction}
\label{sec:1}
More than two thousand years ago, Plato held that our perceptions are imperfect copies of ideal Forms (\emph{Republic}, Books VI--VII). This idea is at the core of the Platonic Representation Hypothesis stating that neural networks trained on different data and modalities converge towards a shared representation of the world as they scale \citep{huh2024}. After correcting for biases in similarity metrics, later work found that local neighborhood representations robustly converge across models \citep{groger2026}. A similar agreement was measured between foundation models of distinct astronomical data modalities \citep{borrell2025} and between EEG foundation models and vision and language models \citep{waehner2026}.

Several fMRI studies have matched similarity structures to decode or predict brain activity \citep{raizada2012,anderson2016}. However, more recent brain decoders have moved away from this approach and are instead trained on specific datasets to map recordings onto a fixed stimulus embedding via gradient descent \citep{defossez2023,gong2024,collas2026,caris2026}. To the best of our knowledge, none of them has leveraged the representational convergence of foundation models across modalities for stimulus decoding.

In this study we ask whether the structure shared between brain states and pretrained models is enough to decode from fMRI what a person hears or sees. Once frozen pretrained models have embedded the stimulus, a few linear maps fitted in closed form should suffice to link it to the brain.

We introduce EIDOS, a brain decoder that:

\begin{itemize}
\item \textbf{Beats trained networks with a closed-form solution.} EIDOS merges pretrained speech and language models into a consensus that keeps the similarity structure they share, and aligns fMRI with it by regularised CCA, without training a neural network. It beats deep networks trained on the same inputs, by 31 points, and by 16 points on another held-out dataset that no design choice used.
\item \textbf{Works across modalities and in both directions.} Changing only the pretrained models for the other modality, EIDOS outperforms the best published decoder of silent video, both when it identifies the video from the fMRI and the fMRI from the video. It matches the best published result on a film, and gives retrieval results on two film datasets where none were published.
\item \textbf{Needs only a fraction of the scans.} EIDOS reaches the full-data accuracy of the next best decoder with less than a fifth of the scans on one dataset and under half on the other.
\end{itemize}

\section{Related Work}
\label{sec:2}
\textbf{Shared structure across models.} \citet{huh2024} measured the overlap of nearest neighbours between vision and language models and found that it grows with model performance. \citet{groger2026} showed that common similarity measures are inflated by model size. In astronomy, the local alignment between foundation models of images and spectra tracks how well they predict physical properties \citep{borrell2025}. In neuroscience, EEG foundation models align with vision and language models in a way that depends on the modality and on the measure \citep{waehner2026}. Other work uses shared items to connect latent spaces. Relative representations describe each item by its similarities to a set of anchor items, which makes different latent spaces comparable \citep{moschella2023}. \citet{maiorca2023} estimate a transformation between two latent spaces from such items. ASIF matches images to captions without any training, through similarities to paired anchors \citep{norelli2023}. We likewise describe each item by its similarities to anchor items, with the brain as one of the spaces.

\textbf{Encoding and decoding models of fMRI.} Encoding models predict brain responses from features of the stimulus \citep{naselaris2011}, from semantic features \citep{huth2016} and from the hidden states of language models \citep{schrimpf2021}. Their fit to the brain improves with the size of the language model \citep{antonello2023} and is best for intermediate layers \citep{caucheteux2022}. On films and TV episodes, TRIBE predicts fMRI from video, sound and text with a transformer trained on the features of three pretrained models, and won the Algonauts 2025 challenge \citep{dascoli2025,gifford2025}. Representational similarity analysis compares brains and models through their similarity matrices \citep{kriegeskorte2008}. \citet{raizada2012} decoded fMRI across people by matching their similarity spaces, and \citet{anderson2016} predicted fMRI patterns from the similarities of stimuli in a model. Decoding inverts the direction of encoding. \citet{tang2023} reconstruct continuous language from fMRI. \citet{vodrahalli2018} matched the fMRI of a film with written descriptions of its scenes through linear maps from a response shared by the participants. Most recent decoders are networks trained with a contrastive loss, which pulls matching pairs together and pushes the others apart \citep{vandenoord2018,radford2021}. They decode images from fMRI \citep{scotti2023,li2026}, video from fMRI \citep{gong2024} and speech from MEG and EEG \citep{defossez2023}. On Cephalonauts One, the dataset paper trains a network with one hidden layer to map one fMRI frame onto embeddings of the stimulus \citep{collas2026}. NOEMA adds a temporal convolution over seven frames and maps them onto three concatenated embeddings, of text, audio and speech \citep{caris2026}. \citet{jalouzot2025} decoded text from LeBel by contrastive retrieval, under another protocol. These decoders learn one map from the fMRI to a fixed target by gradient descent. Ours averages the similarity structures of several pretrained models and aligns the brain with these averages in closed form.

\section{Method}
\label{sec:3}
\textbf{Task and data split.} Our task is to identify an auditory stimulus presented to subjects based on their brain activity via retrieval (Figure~\ref{fig:1}). Each participant heard a long sequence of speech while being scanned in an MRI scanner. Both the stimulus (speech) and fMRI recordings are cut into 2.08-second (1 TR) windows. Train, validation and test splits were defined across sessions, with one session for test, one for validation and the rest for training (Appendix~\ref{app:B}). Since both fMRI and stimuli are available for training windows, EIDOS uses them as \emph{anchors} to which unseen (test and validation) windows are compared.

\textbf{Inputs.} One sample consists of the fMRI of a window is five consecutive frames of the cortical surface. They are centred on the frame the dataset pairs with the window, recorded shortly after it, so that they span the delayed BOLD response. Each frame is reduced by principal component analysis (PCA) over the cortical vertices, fitted on the training sessions only, and the frames are concatenated into a vector $x$. The stimulus is described by many \emph{views} (Appendix~\ref{app:A}). A view is the representation of the stimulus by one layer of one pretrained foundation model, over one stretch of time before the window ends. A language-model view averages the hidden states of one layer of Qwen3-Embedding-8B \citep{zhang2025} over the words heard in the last seconds. A speech view takes one layer of the encoder of the speech-recognition model Parakeet-TDT-0.6B-v3 \citep{sekoyan2025} on the last seconds of audio, averaged over time. A few more views describe the speech just before the window, to which the earliest frames still respond. View $v$ gives a vector $y_v$. Given only the three stretches of stimulus of the best published decoder, embedded by the same three models read at a middle layer, EIDOS stays above that decoder on both datasets (Appendix~\ref{app:E}). No foundation model is trained or fine-tuned. Appendix~\ref{app:B} gives every size. Appendix~\ref{app:E} compares sizes of the fMRI input and layers of the language model, and gives the accuracy without the views of the preceding speech.

\textbf{Consensus of the views.} Each view orders the windows by similarity, imperfectly and in its own coordinates. A consensus merges several views into one target that keeps the order they share. Each view is centred and reduced to its first principal components, fitted on the training sessions. The components keep their share of the view's variance, and every view gets the same total variance. The views are concatenated, and the first $d$ principal components of the concatenation give the consensus $g$. Over the anchors, the similarity matrix of $g$ is the best rank-$d$ approximation of the mean of the views' similarity matrices, each scaled to unit trace. We build three consensuses, from all views, from the language-model views and from the speech views. Appendix~\ref{app:E} compares one map to a consensus with one map per view.

\textbf{Shared coordinates.} The fMRI and a consensus use different coordinates, so their similarities cannot be compared directly. For each consensus, a regularised canonical correlation analysis (CCA; \citealp{hotelling1936}; \citealp{vinod1976}) finds the directions in which the two vary together across the anchors. It takes the anchors' fMRI and consensus vectors and returns two maps and one correlation per pair of directions. Let $C_x$ and $C_g$ be the covariances of the anchors' fMRI and consensus vectors. The fMRI side is whitened by $(C_x + \eta \bar{\lambda}_x I)^{-1/2}$, where $\bar{\lambda}_x$ is the mean eigenvalue of $C_x$, and the consensus side likewise. The singular value decomposition of the whitened cross-covariance gives pairs of directions with canonical correlations $\rho_j$. The maps $L_x$ and $L_g$ combine the whitening and these directions. The \emph{shared coordinates} of a window are $a_m = \rho^{\beta} \odot L_x^{\top} x$ for its fMRI and $b_m = \rho^{\beta} \odot L_g^{\top} g_m$ for consensus $m$. The power $\beta$ gives more weight to the pairs that agree more. The regularisation $\eta$ damps the many directions that the anchors cannot estimate. The three consensuses give three such pairs of maps. Appendix~\ref{app:E} compares this alignment with a ridge regression onto the embeddings.

\textbf{Similarity profiles.} A profile describes an item by its similarities to all anchors. It takes the shared coordinates of one item and returns one number per anchor. The \emph{brain profile} of a test window is $p_m(x) = [\cos(a_m, a_{m,n})]$ for $n = 1$ to $N$, over the $N$ anchors. The \emph{stimulus profile} of a candidate is $q_m(c) = [\cos(b_{m,c}, b_{m,n})]$ for $n = 1$ to $N$. The score of a candidate is the correlation between the two profiles, $S_m(x, c) = \mathrm{corr}(p_m(x), q_m(c))$. A candidate scores high when its similarities to all anchors rise and fall with those of the test window, both measured in the shared coordinates of consensus $m$. Appendix~\ref{app:E} compares this score with a dot product of the shared coordinates.

\textbf{Hub correction.} In high-dimensional retrieval, some candidates are close to almost every query and crowd the top of every ranking. They are called hubs \citep{radovanovic2010}. The correction takes the score matrix of a map and returns standardised scores. Each candidate's scores are standardised by their mean $\mu_c$ and standard deviation $\sigma_c$ over a random sample of anchor fMRI windows, $\tilde{S}_m(x, c) = (S_m(x, c) - \mu_c) / \sigma_c$. A similar correction is standard in retrieval of word translations \citep{conneau2018}. No test window enters these statistics. Appendix~\ref{app:E} gives the accuracy without the correction.

\textbf{Combining the maps.} Each consensus describes the stimulus from another angle, so the three are combined. The combination takes their three score matrices and returns one score, $S(x, c) = \sum_m w_m\, z(\tilde{S}_m(x, c))$. Here $z$ standardises the scores of each test window over the candidates. The weights $w_m \geq 0$ maximise the log-probability of the true window under a softmax over the candidates of the validation session. This is the only part fitted by gradient descent. Cross-validation over the runs of the validation session chooses between learned and equal weights, sets the penalty on the weights, and decides whether to apply the hub correction. Appendix~\ref{app:E} compares three maps with one, and these weights with equal weights.

\begin{figure*}[t]
  \vskip 0.2in
  \begin{center}
    \centerline{\includegraphics[width=\textwidth]{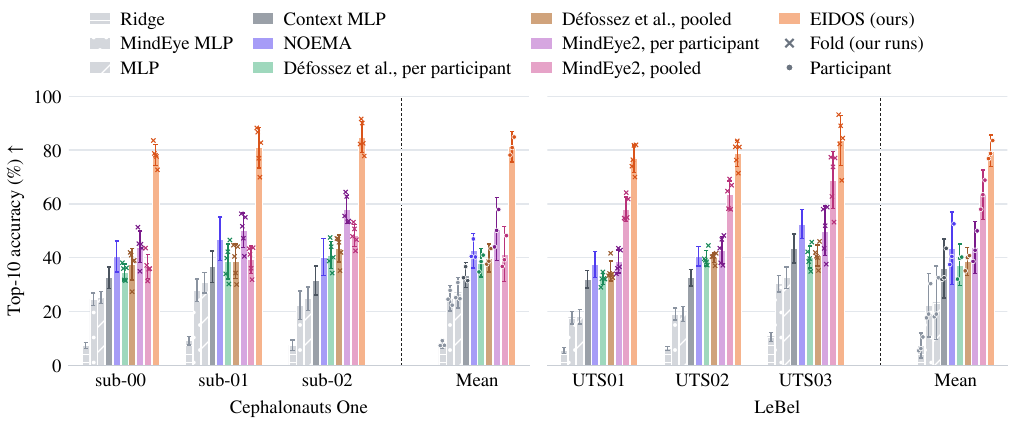}}
    \caption{Top-10 accuracy among the 1,759 to about 2,100 candidates of a test session, on Cephalonauts One (left) and LeBel (right). The participant columns show the mean and standard deviation over five folds, with the folds of our runs as crosses. In the Mean column, the bar and error bar are the mean and 90\,\% Student-t confidence interval over the three participant means, and the circles are the participant means. NOEMA and its four baselines are read from Figure 3 of \citet{caris2026}, to about 0.5 point, and their folds are not drawn. EIDOS reads ten views of the stimulus from two pretrained models. \citet{defossez2023} and MindEye2 \citep{scotti2024} are trained here on the same ten views, for each participant or pooled over the three, to predict EIDOS's consensus of the views. Appendix~\ref{app:D} describes the baselines and gives the numbers.}
    \label{fig:2}
  \end{center}
\end{figure*}

\textbf{Size.} EIDOS keeps one layer of the language model and one span of audio for the speech model, so that a window costs two forward passes of pretrained models. It was chosen on the development folds described below, as the cheapest of several versions within one point of a larger one with 26 views, seven fMRI frames and eight forward passes per window, by a rule fixed before any of the smaller versions was scored on the benchmark (Appendix~\ref{app:B}). Appendix~\ref{app:E} gives the accuracy of the larger version. EIDOS can also be scored without the anchors. Each map then keeps its pairs of highest canonical correlation, the coordinates of the three maps are concatenated into one embedding per test window and per candidate, and the score is their dot product, followed by one hub correction.

\textbf{Evaluation.} We follow the benchmark of the dataset paper \citep{collas2026}. The candidates are all the windows of the test session, about 2,050. The top-10 accuracy is the fraction of test windows whose true window is among the 10 best candidates, and the top-1 accuracy is the fraction for which it is the best one. Chance is 0.5\,\% for the top-10 accuracy. The relative rank of a test window is the rank of its true window divided by the number of candidates, and we report its median over the test windows. Like the published decoders, ours is fitted for each participant separately. Every setting is chosen on the validation session (Appendix~\ref{app:C}). The design itself was chosen on development folds that leave out the benchmark's test sessions. The final design was then scored once on the test sessions. Earlier versions of the method had been scored on the same sessions. From the first version with a consensus on, no choice used a test score.

\textbf{Second dataset.} In LeBel, three of the participants heard the same English stories over 15 sessions \citep{lebel2023}. We keep the participants, exclusions, lag and fold scheme of the best published decoder \citep{caris2026}. In each of five folds, one session is the test session, the next one validates, and the other 13 train. That work does not name its test sessions, so we hold out the last five. The fMRI is the preprocessed voxel responses released with the dataset, whereas that work preprocessed the raw scans itself. The views are rebuilt from the audio and word timings of the dataset with the same foundation models. The design, the grids of settings and the rules that choose them are those of Cephalonauts One, and no design choice used LeBel. Appendix~\ref{app:B} gives the details.

\section{Results}
\label{sec:4}
EIDOS matches or outperforms the best published results wherever a comparison is available. In speech decoding, it also needs far less data than competing decoders to reach the same accuracy, and it fits in under a minute on one GPU.

\subsection{Speech Decoding From fMRI Above the State of the Art}
\label{sec:4.1}
\begin{figure*}[t]
  \vskip 0.2in
  \begin{center}
    \centerline{\includegraphics[width=\textwidth]{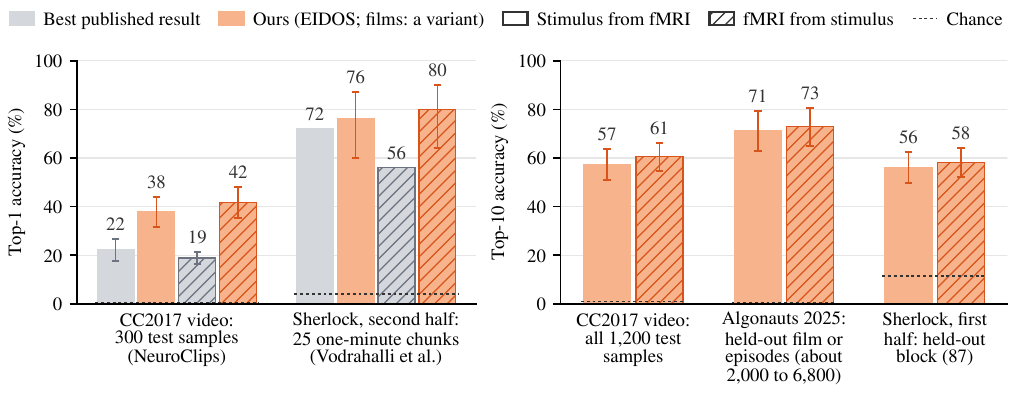}}
    \caption{Left: top-1 accuracy on the published benchmarks the method could be scored on, against the best published result. On CC2017 (silent video; \citealp{gong2024}), each 2-s test sample is ranked among 300, and EIDOS reads the video with two vision models. On the second half of Sherlock (a film; \citealp{vodrahalli2018}), each of 25 one-minute chunks is ranked among the 25, from the average fMRI of 15 participants and written descriptions of the scenes, which EIDOS reads with its language views. Right: top-10 accuracy among all test windows (CC2017) or all windows of a held-out part of a film (Algonauts 2025 and the first half of Sherlock), where no retrieval result is published. On these two films, the decoder is a variant of the larger version of Appendix~\ref{app:B} that reads the video, sound and text through TRIBE's three pretrained models. Solid bars identify the stimulus from the fMRI, hatched bars the fMRI from the stimulus, from the same scores. Dashed lines mark chance. Error bars: standard deviation over participants (3 on CC2017, 4 on Algonauts 2025, 16 on the first half of Sherlock), or the 90\,\% Wilson interval over the 25 chunks of Sherlock's second half. NeuroClips' error bars are the standard deviation of its three published participants; Vodrahalli et al. publish none. Appendix~\ref{app:F} gives the protocols and every number.}
    \label{fig:3}
  \end{center}
\end{figure*}

We begin with the central question: can the speech a participant hears be identified from fMRI alone using EIDOS? We answer it on two datasets, one in French and one in English; the results are shown in Figure~\ref{fig:2}.

EIDOS reaches 81.3 $\pm$ 3.4\,\% top-10 accuracy on Cephalonauts One, 31 points above the next best decoder, a network trained on the same ten views (Figure~\ref{fig:2}, left). Its lowest fold reaches 69.9\,\%. The true window has a median rank between 1 and 2 among about 2,050 candidates. It is the first guess of EIDOS in 51.8 $\pm$ 7.9\,\% of cases. On a published test that ranks each window only against windows at least 10.4 s apart (about 410 candidates), EIDOS more than doubles the best published top-1 accuracy (71.5 $\pm$ 4.8 against 30.3\,\%; Appendix~\ref{app:F.1}).

The gain holds on LeBel, which no design choice used. EIDOS keeps its design there, and the maps of each participant are fitted on that participant's training sessions, as on Cephalonauts One. It reaches 79.7 $\pm$ 3.5\,\%, 16 points above the next best decoder, also trained on the same ten views (Figure~\ref{fig:2}, right). Its lowest fold reaches 68.8\,\%. Its top-1 accuracy is 52.2 $\pm$ 5.9\,\%.

Taken together, these results show that the similarity structure shared with pretrained models identifies heard speech well above previous decoders. The gain also holds on a fully held-out dataset that played no part in the design.

\subsection{Retrieval Beyond Speech, in Both Directions}
\label{sec:4.2}
\begin{figure*}[t]
  \vskip 0.2in
  \begin{center}
    \centerline{\includegraphics[width=\textwidth]{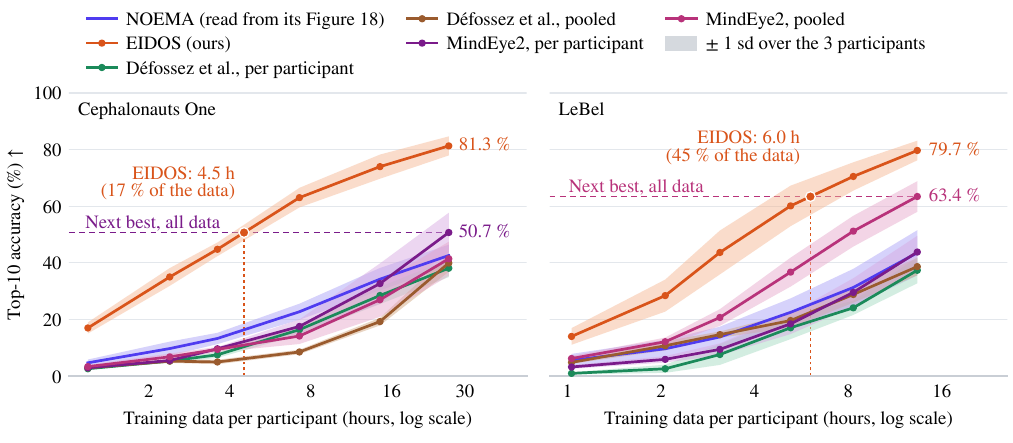}}
    \caption{Top-10 accuracy against the amount of training data per participant (log scale). Every decoder is trained on nested subsets of whole sessions, and the validation and test sessions of every fold stay the same, so each point averages the same five folds. Lines are the mean over the three participants and bands $\pm$ 1 standard deviation over them. NOEMA is read from Figure 18 of \citet{caris2026}, to about 1 point; the other decoders are our runs, as in Figure~\ref{fig:2}. The dashed line is the next best decoder's accuracy with all the data, and the dotted line marks the amount of data at which EIDOS reaches it.}
    \label{fig:4}
  \end{center}
\end{figure*}

Since the method relies only on similarities between items, it should in principle apply to any other stimuli. We therefore test it on video, both from fMRI to stimulus and from stimulus to fMRI (Figure~\ref{fig:3}).

The closed-form method is not tied to speech. Reading the video with two pretrained vision models, V-JEPA 2 and DINOv2, EIDOS identifies two seconds of silent video among 300 test samples of CC2017 \citep{wen2018} in 37.9 $\pm$ 6.1\,\% of cases (three participants, one split), against 22.2\,\% for the best published decoder (Figure~\ref{fig:3}, left). On the second half of Sherlock \citep{chen2017}, from the average fMRI of 15 participants, it picks the written descriptions of the right one-minute chunk among 25 as often as the best published result (76 against 72\,\%, one chunk apart). Read the other way, the same scores identify the fMRI from the stimulus at least as accurately on CC2017, Sherlock and Algonauts 2025, and above the published results (41.8 against 18.8\,\% on CC2017, 80 against 56\,\% on Sherlock). No published work ranks the windows of a held-out part of Algonauts 2025 (four participants watching the series Friends and four films; \citealp{gifford2025}) or of Sherlock's first half for one participant. There the method gives the first results, 71.2 $\pm$ 8.2\,\% and 56.1 $\pm$ 6.4\,\% top-10 (mean $\pm$ standard deviation over 4 and 16 participants; Figure~\ref{fig:3}, right). Reversed, ridge regressions from the consensuses of the same pretrained models to the fMRI also predict brain activity on Algonauts 2025, 0.005 to 0.007 below the single model that won the challenge, with less training data (Appendix~\ref{app:F.4}).

In retrieval, the same procedure therefore extends beyond speech, matching or exceeding published results where these exist.

\subsection{A Fraction of the Data Is Enough}
\label{sec:4.3}
Since fMRI data are costly to acquire, a useful decoder should not depend on very long recordings. We therefore examine how accuracy changes with the amount of training data, as shown in Figure~\ref{fig:4}.

EIDOS needs far less data than the other decoders to reach the same accuracy. On Cephalonauts One, it reaches the accuracy that the next best decoder reaches with all the data, 50.7\,\%, with 4.5 hours of fMRI per participant, 17\,\% of the data (Figure~\ref{fig:4}). On LeBel, it reaches the next best decoder's 63.4\,\% with 6.0 hours, 45\,\% of the data. EIDOS can thus reach the accuracy of competing decoders with a fraction of their scanning time, which is particularly valuable where recordings are scarce.

\subsection{A Closed-Form Translation at a Small Cost}
\label{sec:4.4}
Finally, a decoder must also be practical to fit and run. We therefore compare the computational cost of EIDOS with that of the other decoders, summarised in Table~\ref{tab:1}.

\begin{table}[t]
  \caption{Cost of the decoders. The fMRI input is the count of numbers per window that enter the decoder on Cephalonauts One. Fitted parameters count the coefficients fitted by gradient descent or in closed form on Cephalonauts One, for EIDOS on both the fMRI and the stimulus side (Appendix~\ref{app:B}); the profiles also store the coordinates of the anchors. The fitting time is for one fold on one H100 GPU, with the search over settings and without the forward passes. \textsuperscript{\textdagger}Published \citep{caris2026}, which gives no training time. D{\'e}fossez et al. and MindEye2 are our runs on EIDOS's ten views (Appendix~\ref{app:D}): parameters for one participant; MindEye2's closed-form count is the principal components of its input; D{\'e}fossez et al. was timed on an A100 GPU.}
  \label{tab:1}
  \begin{center}
    \begin{footnotesize}
      \setlength{\tabcolsep}{3.5pt}
      \begin{tabular}{lrrrr}
        \toprule
        \textbf{Decoder}
          & \shortstack[r]{\textbf{fMRI}\\\textbf{input}}
          & \shortstack[r]{\textbf{Fitted}\\\textbf{parameters}}
          & \shortstack[r]{\textbf{Of which in}\\\textbf{closed form}}
          & \shortstack[r]{\textbf{Fitting}\\\textbf{time}} \\
        \midrule
        NOEMA\textsuperscript{\textdagger} & 143,388 & 254 million & ---         & ---            \\
        D{\'e}fossez et al.                & 143,388 & 8.3 million & ---         & \parbox[t]{0.42in}{\raggedleft 2.7 min\\(A100)} \\
        MindEye2                           & 28,672  & 347 million & 84 million  & 5.2 min        \\
        EIDOS                              & 10,240  & 116 million & 116 million & 0.7 min        \\
        \bottomrule
      \end{tabular}
    \end{footnotesize}
  \end{center}
  \vskip -0.1in
\end{table}

EIDOS trains no neural network. It fits its maps in closed form in under a minute on one GPU, and only the three weights that combine them are learned by gradient descent. In all, it fits fewer parameters than the best published decoder (Table~\ref{tab:1}). It describes each window with two forward passes of pretrained models, fewer than that decoder, and reads 7\,\% of its fMRI input. Scored as one embedding per window and a dot product, without the anchors, it reaches 81.1 $\pm$ 3.8\,\% and 79.2 $\pm$ 4.3\,\%, so the similarity profiles add less than one point. Appendix~\ref{app:E} gives what each part of the method adds.

\section{Discussion}
\label{sec:5}
\textbf{What this says about shared representations.} These results are consistent with the Platonic Representation Hypothesis: pretrained representations share enough structure with brain activity to identify stimuli. Language and speech models together also identify heard speech better than either alone, which suggests that the fMRI signal carries information about both what is said and how it sounds.

\textbf{Translating between modalities with the models that already exist.} The method links two modalities through the similarity structure they share with pretrained models. It trains no neural network, so a new pair of modalities needs paired examples and a few matrix decompositions, not a new pretraining. This opens the same route to any pair of modalities whose items pretrained models can embed, such as other brain recordings or images. A new foundation model enters as one more view, and the closed-form maps are refitted in minutes. Because the maps are fitted in closed form, the method also draws much from little paired data (Section~\ref{sec:4.3}), which matters where recordings are scarce.

\textbf{Brain decoding without large-scale pretraining.} The agreement between the brain and foundation models is strong enough to be used, not only measured. A decoder that exploits it improves on trained networks, including networks that read the same pretrained models, without pretraining on brain data and without a neural network trained for each dataset. Because one fit scores both directions, the same decoder can also find the brain recording that a given stimulus evokes. The same alignment could soon serve as a working tool and not only as a way to understand what brains and models share. With paired data from the same participant and a set of candidate stimuli, such a decoder could, for instance, label further recordings with their likely stimulus.

\section{Limitations}
\label{sec:6}
Translation here means retrieval among given candidates, apart from the encoding of Appendix~\ref{app:F.4}. It was tested from fMRI to speech, and in both directions between fMRI and video, films or written descriptions. Other pairs of modalities are untested. Each speech dataset has three participants, and the decoder is fitted for each participant, like previous ones. On LeBel, EIDOS restricted to the three views of the best published decoder is only a few points above that decoder. With their outputs, as in that decoder, and other settings, it falls below it (Appendix~\ref{app:E}). The views of the preceding speech need the windows before each candidate, which the benchmarks provide because their candidates are consecutive. On LeBel, the test sessions and preprocessing of the best published decoder differ from ours, so that comparison is close, not exact. The only maps tested are all linear. These results do not test whether the agreement between brains and models grows with model scale. Decoding is far from open-ended mind reading: it relies on hours of data from a cooperating participant and only chooses among known candidates.

\label{end:main}

\section*{AI Disclosure Statement}

We used large language model assistants to write and run code for the experiments and
the analyses, to suggest and test variants of the method, to draw the figures, to search
the literature, and to draft and edit the text. The authors designed the study, checked
the code, the results, the references and the text, and are responsible for the whole
content of the paper. The main results were recomputed from the stored runs with a
separate script, and every reference was checked against its source.

\section*{Impact Statement}

This paper presents work whose goal is to advance the field of machine learning.
Decoding from brain activity raises the question of mental privacy. The method presented
here is far from open-ended mind reading: it needs hours of fMRI from a cooperating
participant in a scanner, it is fitted for that participant alone, and it only chooses
among candidates that it is given. We use only public datasets, whose authors report
ethics approval and the informed consent of the participants, and we collected no new
data.

\nocite{plato}

\bibliography{references}

\begin{thebibliography}{42}
\providecommand{\natexlab}[1]{#1}
\providecommand{\url}[1]{\texttt{#1}}
\expandafter\ifx\csname urlstyle\endcsname\relax
  \providecommand{\doi}[1]{doi: #1}\else
  \providecommand{\doi}{doi: \begingroup \urlstyle{rm}\Url}\fi

\bibitem[Anderson et~al.(2016)Anderson, Zinszer, and Raizada]{anderson2016}
Anderson, A.~J., Zinszer, B.~D., and Raizada, R. D.~S.
\newblock {Representational similarity encoding for fMRI: Pattern-based
  synthesis to predict brain activity using stimulus-model-similarities}.
\newblock \emph{NeuroImage}, 128:\penalty0 44--53, 2016.

\bibitem[Antonello et~al.(2023)Antonello, Vaidya, and Huth]{antonello2023}
Antonello, R., Vaidya, A., and Huth, A.
\newblock {Scaling laws for language encoding models in fMRI}.
\newblock In \emph{Advances in Neural Information Processing Systems},
  volume~36, pp.\  21895--21907, 2023.

\bibitem[Antonello et~al.(2024)Antonello, Sarma, Tang, Song, and
  Huth]{antonello2024}
Antonello, R.~J., Sarma, N., Tang, J., Song, J., and Huth, A.~G.
\newblock {How Many Bytes Can You Take Out Of Brain-To-Text Decoding?}
\newblock \emph{arXiv preprint arXiv:2405.14055}, 2024.

\bibitem[Borrell et~al.(2025)Borrell, Dillmann, Duraphe, Eris, Iyer,
  Khederlarian, Kumar, Marraffini, Smith, Sourav, {Di Tella}, and
  Wu]{borrell2025}
Borrell, T., Dillmann, S., Duraphe, K., Eris, F., Iyer, K., Khederlarian, A.,
  Kumar, A., Marraffini, G., Smith, M.~J., Sourav, S., {Di Tella}, R., and Wu,
  J.~F.
\newblock {The Platonic Universe: Do foundation models see the same sky?}
\newblock \emph{arXiv preprint arXiv:2509.19453}, 2025.

\bibitem[Caris et~al.(2026)Caris, Jalouzot, Rajabi, Ilinca, Hassayoune,
  Muminov, Delebarre, Fonteneau, Maussion, Thirion, Thual, and
  Collas]{caris2026}
Caris, C., Jalouzot, L., Rajabi, N., Ilinca, G., Hassayoune, A., Muminov, A.,
  Delebarre, T., Fonteneau, C., Maussion, C., Thirion, B., Thual, A., and
  Collas, A.
\newblock {Decoding naturalistic speech from fMRI with temporal modeling and
  multimodal alignment}.
\newblock \emph{arXiv preprint arXiv:2610.22049}, 2026.

\bibitem[Caucheteux \& King(2022)Caucheteux and King]{caucheteux2022}
Caucheteux, C. and King, J.-R.
\newblock {Brains and algorithms partially converge in natural language
  processing}.
\newblock \emph{Communications Biology}, 5\penalty0 (1):\penalty0 134, 2022.

\bibitem[Chen et~al.(2017)Chen, Leong, Honey, Yong, Norman, and
  Hasson]{chen2017}
Chen, J., Leong, Y.~C., Honey, C.~J., Yong, C.~H., Norman, K.~A., and Hasson,
  U.
\newblock {Shared memories reveal shared structure in neural activity across
  individuals}.
\newblock \emph{Nature Neuroscience}, 20\penalty0 (1):\penalty0 115--125, 2017.

\bibitem[Ciferri et~al.(2026)Ciferri, Ferrante, and Toschi]{ciferri2026}
Ciferri, M., Ferrante, M., and Toschi, N.
\newblock {Retrieval-Based Brain Decoding by Alignment, not Complexity}.
\newblock \emph{arXiv preprint arXiv:2606.19081}, 2026.

\bibitem[Collas et~al.(2026)Collas, Jalouzot, Ilinca, Caris, Valabr{\`e}gue,
  Hassayoune, Goncalves, Hueber, Delebarre, Savatovsky, Fonteneau, Maussion,
  Thirion, and Thual]{collas2026}
Collas, A., Jalouzot, L., Ilinca, G., Caris, C., Valabr{\`e}gue, R.,
  Hassayoune, A., Goncalves, D., Hueber, M., Delebarre, T., Savatovsky, J.,
  Fonteneau, C., Maussion, C., Thirion, B., and Thual, A.
\newblock {Cephalonauts One: A deep fMRI dataset for decoding naturalistic
  speech in the human brain}.
\newblock In \emph{Advances in Neural Information Processing Systems,
  Evaluations and Datasets Track}, 2026.

\bibitem[Conneau et~al.(2018)Conneau, Lample, Ranzato, Denoyer, and
  J{\'e}gou]{conneau2018}
Conneau, A., Lample, G., Ranzato, M., Denoyer, L., and J{\'e}gou, H.
\newblock {Word translation without parallel data}.
\newblock In \emph{International Conference on Learning Representations}, 2018.

\bibitem[d'Ascoli et~al.(2025)d'Ascoli, Rapin, Benchetrit, Banville, and
  King]{dascoli2025}
d'Ascoli, S., Rapin, J., Benchetrit, Y., Banville, H., and King, J.-R.
\newblock {TRIBE: TRImodal Brain Encoder for whole-brain fMRI response
  prediction}.
\newblock \emph{arXiv preprint arXiv:2507.22229}, 2025.
\newblock Published at the International Conference on Learning
  Representations, 2026.

\bibitem[D{\'e}fossez et~al.(2023)D{\'e}fossez, Caucheteux, Rapin, Kabeli, and
  King]{defossez2023}
D{\'e}fossez, A., Caucheteux, C., Rapin, J., Kabeli, O., and King, J.-R.
\newblock {Decoding speech perception from non-invasive brain recordings}.
\newblock \emph{Nature Machine Intelligence}, 5\penalty0 (10):\penalty0
  1097--1107, 2023.

\bibitem[Gifford et~al.(2025)Gifford, Bersch, St-Laurent, Pinsard, Boyle,
  Bellec, Oliva, Roig, and Cichy]{gifford2025}
Gifford, A.~T., Bersch, D., St-Laurent, M., Pinsard, B., Boyle, J., Bellec, L.,
  Oliva, A., Roig, G., and Cichy, R.~M.
\newblock {The Algonauts Project 2025 Challenge: How the Human Brain Makes
  Sense of Multimodal Movies}.
\newblock \emph{arXiv preprint arXiv:2501.00504}, 2025.

\bibitem[Gong et~al.(2024)Gong, Bao, Zhang, Wan, Miao, Wang, Zhu, Wang, Xu, Hu,
  Liu, and Zhang]{gong2024}
Gong, Z., Bao, G., Zhang, Q., Wan, Z., Miao, D., Wang, S., Zhu, L., Wang, C.,
  Xu, R., Hu, L., Liu, K., and Zhang, Y.
\newblock {NeuroClips: Towards High-fidelity and Smooth fMRI-to-Video
  Reconstruction}.
\newblock In \emph{Advances in Neural Information Processing Systems},
  volume~37, pp.\  51655--51683, 2024.

\bibitem[Gr{\"o}ger et~al.(2026)Gr{\"o}ger, Wen, and Brbi{\'c}]{groger2026}
Gr{\"o}ger, F., Wen, S., and Brbi{\'c}, M.
\newblock {Revisiting the Platonic Representation Hypothesis: An Aristotelian
  View}.
\newblock In \emph{Proceedings of the 43rd International Conference on Machine
  Learning}, volume 306 of \emph{Proceedings of Machine Learning Research},
  pp.\  36724--36766. PMLR, 2026.

\bibitem[Hotelling(1936)]{hotelling1936}
Hotelling, H.
\newblock {Relations between two sets of variates}.
\newblock \emph{Biometrika}, 28\penalty0 (3--4):\penalty0 321--377, 1936.

\bibitem[Huh et~al.(2024)Huh, Cheung, Wang, and Isola]{huh2024}
Huh, M., Cheung, B., Wang, T., and Isola, P.
\newblock {Position: The Platonic Representation Hypothesis}.
\newblock In \emph{Proceedings of the 41st International Conference on Machine
  Learning}, volume 235 of \emph{Proceedings of Machine Learning Research},
  pp.\  20617--20642. PMLR, 2024.

\bibitem[Huth et~al.(2016)Huth, de~Heer, Griffiths, Theunissen, and
  Gallant]{huth2016}
Huth, A.~G., de~Heer, W.~A., Griffiths, T.~L., Theunissen, F.~E., and Gallant,
  J.~L.
\newblock {Natural speech reveals the semantic maps that tile human cerebral
  cortex}.
\newblock \emph{Nature}, 532\penalty0 (7600):\penalty0 453--458, 2016.

\bibitem[Jalouzot et~al.(2025)Jalouzot, Thual, Lakretz, Pallier, and
  Thirion]{jalouzot2025}
Jalouzot, L., Thual, A., Lakretz, Y., Pallier, C., and Thirion, B.
\newblock {Optimizing fMRI Data Acquisition for Decoding Natural Speech with
  Limited Participants}.
\newblock \emph{arXiv preprint arXiv:2505.21304}, 2025.

\bibitem[Kriegeskorte et~al.(2008)Kriegeskorte, Mur, and
  Bandettini]{kriegeskorte2008}
Kriegeskorte, N., Mur, M., and Bandettini, P.
\newblock {Representational similarity analysis -- connecting the branches of
  systems neuroscience}.
\newblock \emph{Frontiers in Systems Neuroscience}, 2:\penalty0 4, 2008.

\bibitem[LeBel et~al.(2023)LeBel, Wagner, Jain, Adhikari-Desai, Gupta,
  Morgenthal, Tang, Xu, and Huth]{lebel2023}
LeBel, A., Wagner, L., Jain, S., Adhikari-Desai, A., Gupta, B., Morgenthal, A.,
  Tang, J., Xu, L., and Huth, A.~G.
\newblock {A natural language fMRI dataset for voxelwise encoding models}.
\newblock \emph{Scientific Data}, 10\penalty0 (1):\penalty0 555, 2023.

\bibitem[Li et~al.(2026)Li, Ye, Wang, and Jia]{li2026}
Li, D., Ye, F., Wang, L., and Jia, X.
\newblock {A foundation model of visual brain activity across modalities and
  species}.
\newblock \emph{arXiv preprint arXiv:2612.24909}, 2026.

\bibitem[Maiorca et~al.(2023)Maiorca, Moschella, Norelli, Fumero, Locatello,
  and Rodol{\`a}]{maiorca2023}
Maiorca, V., Moschella, L., Norelli, A., Fumero, M., Locatello, F., and
  Rodol{\`a}, E.
\newblock {Latent Space Translation via Semantic Alignment}.
\newblock In \emph{Advances in Neural Information Processing Systems},
  volume~36, pp.\  55394--55414, 2023.

\bibitem[Moschella et~al.(2023)Moschella, Maiorca, Fumero, Norelli, Locatello,
  and Rodol{\`a}]{moschella2023}
Moschella, L., Maiorca, V., Fumero, M., Norelli, A., Locatello, F., and
  Rodol{\`a}, E.
\newblock {Relative representations enable zero-shot latent space
  communication}.
\newblock In \emph{International Conference on Learning Representations}, 2023.

\bibitem[Naselaris et~al.(2011)Naselaris, Kay, Nishimoto, and
  Gallant]{naselaris2011}
Naselaris, T., Kay, K.~N., Nishimoto, S., and Gallant, J.~L.
\newblock {Encoding and decoding in fMRI}.
\newblock \emph{NeuroImage}, 56\penalty0 (2):\penalty0 400--410, 2011.

\bibitem[Norelli et~al.(2023)Norelli, Fumero, Maiorca, Moschella, Rodol{\`a},
  and Locatello]{norelli2023}
Norelli, A., Fumero, M., Maiorca, V., Moschella, L., Rodol{\`a}, E., and
  Locatello, F.
\newblock {ASIF: Coupled Data Turns Unimodal Models to Multimodal without
  Training}.
\newblock In \emph{Advances in Neural Information Processing Systems},
  volume~36, pp.\  15303--15319, 2023.

\bibitem[Plato()]{plato}
Plato.
\newblock {Republic, Books VI--VII}.

\bibitem[Radford et~al.(2021)Radford, Kim, Hallacy, Ramesh, Goh, Agarwal,
  Sastry, Askell, Mishkin, Clark, Krueger, and Sutskever]{radford2021}
Radford, A., Kim, J.~W., Hallacy, C., Ramesh, A., Goh, G., Agarwal, S., Sastry,
  G., Askell, A., Mishkin, P., Clark, J., Krueger, G., and Sutskever, I.
\newblock {Learning Transferable Visual Models From Natural Language
  Supervision}.
\newblock In \emph{Proceedings of the 38th International Conference on Machine
  Learning}, volume 139 of \emph{Proceedings of Machine Learning Research},
  pp.\  8748--8763. PMLR, 2021.

\bibitem[Radovanovi{\'c} et~al.(2010)Radovanovi{\'c}, Nanopoulos, and
  Ivanovi{\'c}]{radovanovic2010}
Radovanovi{\'c}, M., Nanopoulos, A., and Ivanovi{\'c}, M.
\newblock {Hubs in Space: Popular Nearest Neighbors in High-Dimensional Data}.
\newblock \emph{Journal of Machine Learning Research}, 11\penalty0
  (86):\penalty0 2487--2531, 2010.

\bibitem[Raizada \& Connolly(2012)Raizada and Connolly]{raizada2012}
Raizada, R. D.~S. and Connolly, A.~C.
\newblock {What Makes Different People's Representations Alike: Neural
  Similarity Space Solves the Problem of Across-subject fMRI Decoding}.
\newblock \emph{Journal of Cognitive Neuroscience}, 24\penalty0 (4):\penalty0
  868--877, 2012.

\bibitem[Schrimpf et~al.(2021)Schrimpf, Blank, Tuckute, Kauf, Hosseini,
  Kanwisher, Tenenbaum, and Fedorenko]{schrimpf2021}
Schrimpf, M., Blank, I.~A., Tuckute, G., Kauf, C., Hosseini, E.~A., Kanwisher,
  N., Tenenbaum, J.~B., and Fedorenko, E.
\newblock {The neural architecture of language: Integrative modeling converges
  on predictive processing}.
\newblock \emph{Proceedings of the National Academy of Sciences}, 118\penalty0
  (45):\penalty0 e2105646118, 2021.

\bibitem[Scotti et~al.(2023)Scotti, Banerjee, Goode, Shabalin, Nguyen, Cohen,
  Dempster, Verlinde, Yundler, Weisberg, Norman, and Abraham]{scotti2023}
Scotti, P.~S., Banerjee, A., Goode, J., Shabalin, S., Nguyen, A., Cohen, E.,
  Dempster, A.~J., Verlinde, N., Yundler, E., Weisberg, D., Norman, K.~A., and
  Abraham, T.~M.
\newblock {Reconstructing the Mind's Eye: fMRI-to-Image with Contrastive
  Learning and Diffusion Priors}.
\newblock In \emph{Advances in Neural Information Processing Systems},
  volume~36, pp.\  24705--24728, 2023.

\bibitem[Scotti et~al.(2024)Scotti, Tripathy, Torrico~Villanueva, Kneeland,
  Chen, Narang, Santhirasegaran, Xu, Naselaris, Norman, and
  Abraham]{scotti2024}
Scotti, P.~S., Tripathy, M., Torrico~Villanueva, C.~K., Kneeland, R., Chen, T.,
  Narang, A., Santhirasegaran, C., Xu, J., Naselaris, T., Norman, K.~A., and
  Abraham, T.~M.
\newblock {MindEye2: Shared-Subject Models Enable fMRI-To-Image With 1 Hour of
  Data}.
\newblock In \emph{Proceedings of the 41st International Conference on Machine
  Learning}, volume 235 of \emph{Proceedings of Machine Learning Research},
  pp.\  44038--44059. PMLR, 2024.

\bibitem[Sekoyan et~al.(2025)Sekoyan, Koluguri, Tadevosyan, Zelasko, Bartley,
  Karpov, Balam, and Ginsburg]{sekoyan2025}
Sekoyan, M., Koluguri, N.~R., Tadevosyan, N., Zelasko, P., Bartley, T., Karpov,
  N., Balam, J., and Ginsburg, B.
\newblock {Canary-1B-v2 \& Parakeet-TDT-0.6B-v3: Efficient and High-Performance
  Models for Multilingual ASR and AST}.
\newblock \emph{arXiv preprint arXiv:2509.14128}, 2025.

\bibitem[Tang et~al.(2023)Tang, LeBel, Jain, and Huth]{tang2023}
Tang, J., LeBel, A., Jain, S., and Huth, A.~G.
\newblock {Semantic reconstruction of continuous language from non-invasive
  brain recordings}.
\newblock \emph{Nature Neuroscience}, 26\penalty0 (5):\penalty0 858--866, 2023.

\bibitem[van~den Oord et~al.(2018)van~den Oord, Li, and
  Vinyals]{vandenoord2018}
van~den Oord, A., Li, Y., and Vinyals, O.
\newblock {Representation Learning with Contrastive Predictive Coding}.
\newblock \emph{arXiv preprint arXiv:1807.03748}, 2018.

\bibitem[Vinod(1976)]{vinod1976}
Vinod, H.~D.
\newblock {Canonical ridge and econometrics of joint production}.
\newblock \emph{Journal of Econometrics}, 4\penalty0 (2):\penalty0 147--166,
  1976.

\bibitem[Vodrahalli et~al.(2018)Vodrahalli, Chen, Liang, Baldassano, Chen,
  Yong, Honey, Hasson, Ramadge, Norman, and Arora]{vodrahalli2018}
Vodrahalli, K., Chen, P.-H., Liang, Y., Baldassano, C., Chen, J., Yong, E.,
  Honey, C., Hasson, U., Ramadge, P., Norman, K.~A., and Arora, S.
\newblock {Mapping between fMRI responses to movies and their natural language
  annotations}.
\newblock \emph{NeuroImage}, 180:\penalty0 223--231, 2018.

\bibitem[Waehner et~al.(2026)Waehner, Tagliazucchi, Sitt, Wassermann,
  Marraffini, and Borrell]{waehner2026}
Waehner, N., Tagliazucchi, E., Sitt, J., Wassermann, D., Marraffini, G. F.~G.,
  and Borrell, T.
\newblock {The Platonic Brain: Representational Convergence in EEG Foundation
  Models}.
\newblock \emph{arXiv preprint arXiv:2611.05097}, 2026.

\bibitem[Wen et~al.(2018)Wen, Shi, Zhang, Lu, Cao, and Liu]{wen2018}
Wen, H., Shi, J., Zhang, Y., Lu, K.-H., Cao, J., and Liu, Z.
\newblock {Neural Encoding and Decoding with Deep Learning for Dynamic Natural
  Vision}.
\newblock \emph{Cerebral Cortex}, 28\penalty0 (12):\penalty0 4136--4160, 2018.
\newblock Data: Purdue University Research Repository, doi:10.4231/R7SF2TCW.

\bibitem[Xiao et~al.(2025)Xiao, Chan, Zhang, Xu, Aljunied, and Rong]{xiao2025}
Xiao, C., Chan, H.~P., Zhang, H., Xu, W., Aljunied, M., and Rong, Y.
\newblock {Scaling Language-Centric Omnimodal Representation Learning}.
\newblock In \emph{Advances in Neural Information Processing Systems},
  volume~38, pp.\  158370--158401, 2025.

\bibitem[Zhang et~al.(2025)Zhang, Li, Long, Zhang, Lin, Yang, Xie, Yang, Liu,
  Lin, Huang, and Zhou]{zhang2025}
Zhang, Y., Li, M., Long, D., Zhang, X., Lin, H., Yang, B., Xie, P., Yang, A.,
  Liu, D., Lin, J., Huang, F., and Zhou, J.
\newblock {Qwen3 Embedding: Advancing Text Embedding and Reranking Through
  Foundation Models}.
\newblock \emph{arXiv preprint arXiv:2506.05176}, 2025.

\end{thebibliography}
\bibliographystyle{icml2027}

\newpage
\appendix
\onecolumn

\section{Stimulus Views}
\label{app:A}
\begin{center}
\small
\begin{tabular}{>{\raggedright\arraybackslash}p{\dimexpr 0.158\linewidth-2\tabcolsep\relax}>{\raggedright\arraybackslash}p{\dimexpr 0.498\linewidth-2\tabcolsep\relax}>{\raggedright\arraybackslash}p{\dimexpr 0.215\linewidth-2\tabcolsep\relax}>{\raggedright\arraybackslash}p{\dimexpr 0.128\linewidth-2\tabcolsep\relax}}
\toprule
\textbf{View} & \textbf{Foundation model} & \textbf{Input before the end of the window} & \textbf{Dimension} \\
\midrule
Language, layer 20, over 2 or 10 s & Qwen3-Embedding-8B read as a language model, hidden states averaged over the tokens of the words that end in the last 2 or 10 s & the words of the last 30 s & 4,096 \\
Speech, 3 s & Parakeet-TDT-0.6B-v3, penultimate encoder layer, mean over time & the last 3 s of audio & 1,024 \\
Speech, layer 12, 3 s & Parakeet-TDT-0.6B-v3, encoder layer 12, mean over time & the last 3 s of audio & 1,024 \\
Preceding speech & the speech view over 3 s and the layer-20 view over 2 s of the three windows that end 2.08, 4.16 and 6.24 s earlier & as for those views & 1,024 and 4,096 \\
NOEMA's views: text, layer 20, 10 s & Qwen3-Embedding-8B read as a language model, hidden states averaged over the tokens of the words that end in the last 10 s & the words of the last 10 s & 4,096 \\
NOEMA's views: speech, layer 12 & Parakeet-TDT-0.6B-v3, encoder layer 12, mean over time & the last 2.08 s of audio (2.0 s on LeBel) & 1,024 \\
NOEMA's views: audio, 10 s & LCO-Embedding-Omni-7B \citep{xiao2025} & the last 10 s of audio (released with Cephalonauts One) & 3,584 \\
\bottomrule
\end{tabular}
\end{center}
The consensus of all views takes the ten views. The language-model consensus takes the two language views and the three preceding layer-20 views. The speech consensus takes the two speech views and the three preceding speech views. One forward pass of the language model gives both language views and one of the speech model gives both speech views, so a window costs two forward passes. The views of the preceding speech reuse the passes of the earlier windows.

EIDOS on NOEMA's views (Appendix~\ref{app:E}) reads NOEMA's three stretches of stimulus with NOEMA's three models: the words of the last 10 s, the last 10 s of audio and the audio of the window itself. The language and speech models are read at a middle layer instead of at their output. Its consensus takes the three views, and each view also gets a map of its own. The fMRI input and the settings are those of EIDOS. On LeBel the audio embeddings are not released, and we extract them in the same way. Our extraction reproduces those released with Cephalonauts One (cosine 0.999 on 64 windows).

\section{Data, Sizes and Settings}
\label{app:B}
\begin{itemize}
\item \textbf{fMRI.} The dataset's decoder-ready release: cortical surface with 20,484 vertices, one frame every 2.08 s, each window paired with the frame recorded about 2.5 s after it. Five frames per window, the paired frame in the middle. 2,048 principal components per frame, so $x$ has 10,240 numbers.
\item \textbf{Sessions.} Sessions are numbered 0 to 23. The test session is one of sessions 19 to 23, the validation session is the next one, and session 19 validates test session 23. About 45,000 anchors per fold. The design was chosen on development folds that keep sessions 0 to 18 only, where one of sessions 14 to 18 is the test session, the next one validates and the other 17 train.
\item \textbf{Consensus and CCA.} 512 principal components per view. For each consensus, $d \in$ \{1,024, 2,048\}, regularisation $\eta$ $\in$ \{0.1, 1, 10, 100\} and power $\beta$ $\in$ \{0, 0.5, 1, 2, 4\}, chosen on the validation session by the median relative rank.
\item \textbf{Weights of the three maps.} Non-negative through a softplus, 300 steps of Adam. Penalty on the squared weights in \{0, 0.001, 0.01, 0.1\}, or equal weights. Hub correction on or off. Chosen by cross-validation over the five runs of the validation session, by median relative rank.
\item \textbf{Hub correction.} 2,000 anchor fMRI windows drawn at random. The similarity of an anchor to itself is masked.
\item \textbf{Choice of the size.} The larger version reads seven fMRI frames of 4,096 principal components (28,672 numbers) and 26 views from eight forward passes: layers 14, 20 and 26 of the language model, the speech model on 1 to 12 s of audio at four of its layers, and the audio model. It keeps 960 principal components per view, with $d \in$ \{2,048, 4,096\}. Three smaller versions, with 2, 3 and 7 forward passes per window, were each scored in three ways on the development folds. The three ways are with profiles, as three maps without anchors, and as one embedding. The rule, fixed in advance, took the cheapest version within one point of the larger one there (79.4 $\pm$ 5.3\,\%), with the simplest scoring first. It chose two forward passes with profiles (78.5 $\pm$ 6.0\,\%). With an earlier version of two forward passes, three language-model layers and larger settings (77.9 $\pm$ 6.2\,\%), ten small versions were scored on the development folds. Without anchors, each map keeps $k \in$ \{32, 64, \ldots{}, 2,048, all\} pairs, chosen on the validation session, and the single embedding had 224 to 1,280 numbers on Cephalonauts One.
\item \textbf{LeBel.} Participants UTS01, UTS02 and UTS03 of OpenNeuro ds003020. The preprocessed responses released with the dataset: 81,126, 94,251 and 95,556 cortical voxels, one volume every 2.0 s, each voxel z-scored within each story. Each window is paired with the volume that starts 2.5 s after it ends, NOEMA's lag. Windows need 10 s of audio and 20 words before their end, which keeps 27,608 windows per participant. Sessions 2 to 12, 14, 15, 18 and 20, without the localiser runs and one story heard ten times, as in NOEMA. The test session is one of sessions 12, 14, 15, 18 and 20, the validation session is the next one, and session 12 validates test session 20. About 24,000 anchors per fold. 2,048 principal components per volume, computed from the window-by-window matrix because voxels outnumber windows. NOEMA's numbers on LeBel are the mean over the same three participants (\citealp{caris2026}, Section 5.1 and Appendix E).
\item \textbf{Parameter counts.} The pretrained foundation models are not counted, for us or for NOEMA. NOEMA's count, 254 million, is the one its authors report. For EIDOS, with d = 1,024 or 2,048 for each map: the principal components of the fMRI frames, 42 million coefficients (20,484 vertices $\times$ 2,048); the brain side of each map, 10,240 $\times$ d; the principal components of the ten views, 13 million; each consensus, 512 $\times$ d for each view it merges; the stimulus side of each map, d $\times$ d. The validation session chooses d for each map in each fold, so the count differs between the 15 fits on Cephalonauts One (three participants, five folds), from 100 million to 133 million. Table~\ref{tab:1} gives the median fit, 116 million, of which 84 million on the brain side. Three weights are fitted by gradient descent.
\end{itemize}

\section{What Is Fitted on What}
\label{app:C}
\begin{center}
\small
\begin{tabular}{>{\raggedright\arraybackslash}p{\dimexpr 0.491\linewidth-2\tabcolsep\relax}>{\raggedright\arraybackslash}p{\dimexpr 0.509\linewidth-2\tabcolsep\relax}}
\toprule
\textbf{Quantity} & \textbf{Fitted on} \\
\midrule
Principal components, consensus features, covariances, canonical maps, anchors, hub statistics & the training sessions (22 on Cephalonauts One, 13 on LeBel) \\
$\eta$, $\beta$ and d of each map, the three weights and their penalty, use of the hub correction & the validation session \\
The design (views, consensuses, preceding speech) & development folds of Cephalonauts One (sessions 0 to 18) \\
Reported metrics & the test sessions; the final design was scored once, after four earlier designs with a consensus and several without \\
\bottomrule
\end{tabular}
\end{center}

\section{Numbers Behind Figure 2 and Table 1}
\label{app:D}
{\footnotesize
\begin{longtable}{>{\raggedright\arraybackslash}p{\dimexpr 0.195\linewidth-2\tabcolsep\relax}>{\raggedright\arraybackslash}p{\dimexpr 0.061\linewidth-2\tabcolsep\relax}>{\raggedright\arraybackslash}p{\dimexpr 0.122\linewidth-2\tabcolsep\relax}>{\raggedright\arraybackslash}p{\dimexpr 0.122\linewidth-2\tabcolsep\relax}>{\raggedright\arraybackslash}p{\dimexpr 0.122\linewidth-2\tabcolsep\relax}>{\raggedright\arraybackslash}p{\dimexpr 0.122\linewidth-2\tabcolsep\relax}>{\raggedright\arraybackslash}p{\dimexpr 0.134\linewidth-2\tabcolsep\relax}>{\raggedright\arraybackslash}p{\dimexpr 0.122\linewidth-2\tabcolsep\relax}}
\caption{Cephalonauts One, test sessions 19 to 23. Top-10 accuracy (\%) per participant: mean $\pm$ standard deviation over five folds. Mean: mean $\pm$ standard deviation of the three participant means. Median relative rank (\%) and top-1 accuracy (\%): mean over participants, $\pm$ standard deviation for ours. Chance: 0.5\,\% top-10 accuracy and 50\,\% median relative rank. \textsuperscript{\textdaggerdbl}Values per participant and standard deviations read from Figure 3 of \citet{caris2026}, to about 0.5 point. NOEMA's mean top-10 accuracy, median rank and top-1 accuracy are the published ones (their Section 5.1 and Appendix E). The other means are computed from the values read, and the median rank and top-1 accuracy in the Context MLP row are those of their seven-frame MLP. Ridge is a ridge regression on the centre frame. MLP is the one-hidden-layer network of the dataset paper. MindEye MLP is a deeper residual network \citep{scotti2023}. Context MLP is the MLP on seven concatenated frames. All four predict NOEMA's three embeddings. \citet{defossez2023} and MindEye2 \citep{scotti2024} are our runs on our folds, without hub correction, trained with a contrastive loss to predict EIDOS's consensus of its ten views, for each participant or pooled over the three (Table~\ref{tab:1} gives their sizes). With the hub correction, the best of them reaches 54.0 $\pm$ 7.5\,\% (MindEye2, per participant).}\label{tab:2}\\
\toprule
\textbf{Decoder} & \textbf{Views} & \textbf{sub-00} & \textbf{sub-01} & \textbf{sub-02} & \textbf{Mean} & \textbf{Median relative rank} & \textbf{Top-1} \\
\midrule
\endfirsthead
\toprule
\textbf{Decoder} & \textbf{Views} & \textbf{sub-00} & \textbf{sub-01} & \textbf{sub-02} & \textbf{Mean} & \textbf{Median relative rank} & \textbf{Top-1} \\
\midrule
\endhead
\bottomrule
\endfoot
Ridge\textsuperscript{\textdaggerdbl} & 3 & 7.4 $\pm$ 1.1 & 9.2 $\pm$ 1.5 & 7.5 $\pm$ 2.0 & 8.0 $\pm$ 1.0 & --- & --- \\
MindEye MLP\textsuperscript{\textdaggerdbl} & 3 & 24.6 $\pm$ 2.3 & 27.9 $\pm$ 4.2 & 22.4 $\pm$ 5.3 & 25.0 $\pm$ 2.8 & --- & --- \\
MLP\textsuperscript{\textdaggerdbl} & 3 & 25.2 $\pm$ 2.2 & 30.8 $\pm$ 3.8 & 24.8 $\pm$ 4.3 & 26.9 $\pm$ 3.4 & --- & --- \\
Context MLP\textsuperscript{\textdaggerdbl} & 3 & 32.6 $\pm$ 4.0 & 36.7 $\pm$ 5.9 & 31.5 $\pm$ 5.4 & 33.6 $\pm$ 2.7 & 1.46 & 7.7 \\
NOEMA\textsuperscript{\textdaggerdbl} & 3 & 40.5 $\pm$ 5.8 & 47.0 $\pm$ 8.1 & 40.3 $\pm$ 6.8 & 42.7 $\pm$ 3.8 & 0.87 & 12.0 \\
D{\'e}fossez et al., per participant & 10 & 34.8 $\pm$ 2.9 & 38.6 $\pm$ 6.5 & 41.0 $\pm$ 5.1 & 38.1 $\pm$ 3.1 & 1.01 $\pm$ 0.15 & 9.7 $\pm$ 1.5 \\
D{\'e}fossez et al., pooled & 10 & 37.6 $\pm$ 5.9 & 38.7 $\pm$ 6.4 & 43.4 $\pm$ 5.0 & 39.9 $\pm$ 3.1 & 0.91 $\pm$ 0.16 & 10.9 $\pm$ 1.3 \\
MindEye2, per participant & 10 & 44.0 $\pm$ 5.9 & 50.2 $\pm$ 6.4 & 57.9 $\pm$ 5.3 & 50.7 $\pm$ 7.0 & 0.55 $\pm$ 0.22 & 19.0 $\pm$ 5.5 \\
MindEye2, pooled & 10 & 36.8 $\pm$ 4.4 & 39.3 $\pm$ 5.1 & 48.2 $\pm$ 4.1 & 41.4 $\pm$ 6.0 & 0.93 $\pm$ 0.30 & 13.5 $\pm$ 3.3 \\
\textbf{EIDOS (ours)} & 10 & 78.1 $\pm$ 3.9 & 80.9 $\pm$ 7.5 & 84.8 $\pm$ 5.8 & 81.3 $\pm$ 3.4 & 0.07 $\pm$ 0.02 & 51.8 $\pm$ 7.9 \\
\end{longtable}
}
{\footnotesize
\begin{longtable}{>{\raggedright\arraybackslash}p{\dimexpr 0.193\linewidth-2\tabcolsep\relax}>{\raggedright\arraybackslash}p{\dimexpr 0.060\linewidth-2\tabcolsep\relax}>{\raggedright\arraybackslash}p{\dimexpr 0.120\linewidth-2\tabcolsep\relax}>{\raggedright\arraybackslash}p{\dimexpr 0.120\linewidth-2\tabcolsep\relax}>{\raggedright\arraybackslash}p{\dimexpr 0.133\linewidth-2\tabcolsep\relax}>{\raggedright\arraybackslash}p{\dimexpr 0.120\linewidth-2\tabcolsep\relax}>{\raggedright\arraybackslash}p{\dimexpr 0.133\linewidth-2\tabcolsep\relax}>{\raggedright\arraybackslash}p{\dimexpr 0.120\linewidth-2\tabcolsep\relax}}
\caption{LeBel, test sessions 12, 14, 15, 18 and 20, with NOEMA's participants, exclusions and lag, and our choice of test sessions. Columns as in Table~\ref{tab:2}. Chance: about 0.56\,\% top-10 accuracy (1,759 to 1,867 candidates). \textsuperscript{\textdaggerdbl}As in Table~\ref{tab:2}. \textsuperscript{\textdagger}Published, with another protocol (one text target, a lag of 6 s and other held-out stories). D{\'e}fossez et al. and MindEye2: our runs as in Table~\ref{tab:2}. With the hub correction, the best of them reaches 70.3 $\pm$ 4.7\,\% (MindEye2, pooled).}\label{tab:3}\\
\toprule
\textbf{Decoder} & \textbf{Views} & \textbf{UTS01} & \textbf{UTS02} & \textbf{UTS03} & \textbf{Mean} & \textbf{Median relative rank} & \textbf{Top-1} \\
\midrule
\endfirsthead
\toprule
\textbf{Decoder} & \textbf{Views} & \textbf{UTS01} & \textbf{UTS02} & \textbf{UTS03} & \textbf{Mean} & \textbf{Median relative rank} & \textbf{Top-1} \\
\midrule
\endhead
\bottomrule
\endfoot
\citet{jalouzot2025}\textsuperscript{\textdagger} & 1 & --- & --- & --- & 27 & --- & --- \\
Ridge\textsuperscript{\textdaggerdbl} & 3 & 5.5 $\pm$ 1.1 & 6.3 $\pm$ 0.8 & 10.6 $\pm$ 1.6 & 7.5 $\pm$ 2.7 & --- & --- \\
MindEye MLP\textsuperscript{\textdaggerdbl} & 3 & 17.7 $\pm$ 2.3 & 19.1 $\pm$ 2.2 & 30.4 $\pm$ 3.1 & 22.4 $\pm$ 7.0 & --- & --- \\
MLP\textsuperscript{\textdaggerdbl} & 3 & 18.1 $\pm$ 2.7 & 19.1 $\pm$ 2.8 & 32.6 $\pm$ 4.0 & 23.3 $\pm$ 8.1 & --- & --- \\
Context MLP\textsuperscript{\textdaggerdbl} & 3 & 32.0 $\pm$ 3.2 & 32.6 $\pm$ 3.1 & 43.5 $\pm$ 5.4 & 36.0 $\pm$ 6.5 & 1.45 & 10.0 \\
NOEMA\textsuperscript{\textdaggerdbl} & 3 & 37.5 $\pm$ 4.8 & 40.5 $\pm$ 3.6 & 52.6 $\pm$ 5.4 & 43.6 $\pm$ 8.0 & 0.93 & 13.6 \\
D{\'e}fossez et al., per participant & 10 & 32.1 $\pm$ 2.0 & 39.8 $\pm$ 2.8 & 40.2 $\pm$ 4.1 & 37.4 $\pm$ 4.6 & 1.25 $\pm$ 0.37 & 10.3 $\pm$ 1.4 \\
D{\'e}fossez et al., pooled & 10 & 35.1 $\pm$ 3.7 & 40.0 $\pm$ 1.8 & 40.8 $\pm$ 3.9 & 38.7 $\pm$ 3.1 & 1.13 $\pm$ 0.22 & 10.7 $\pm$ 1.1 \\
MindEye2, per participant & 10 & 38.6 $\pm$ 4.3 & 42.8 $\pm$ 5.0 & 50.0 $\pm$ 9.2 & 43.8 $\pm$ 5.7 & 0.97 $\pm$ 0.28 & 14.9 $\pm$ 3.0 \\
MindEye2, pooled & 10 & 58.0 $\pm$ 4.6 & 63.4 $\pm$ 5.1 & 68.8 $\pm$ 10.5 & 63.4 $\pm$ 5.4 & 0.28 $\pm$ 0.08 & 28.6 $\pm$ 4.4 \\
\textbf{EIDOS (ours)} & 10 & 76.8 $\pm$ 5.1 & 78.7 $\pm$ 4.8 & 83.5 $\pm$ 9.3 & 79.7 $\pm$ 3.5 & 0.08 $\pm$ 0.01 & 52.2 $\pm$ 5.9 \\
\end{longtable}
}

\section{What Each Part of the Method Adds}
\label{app:E}
{\small
\begin{longtable}{>{\raggedright\arraybackslash}p{\dimexpr 0.648\linewidth-2\tabcolsep\relax}>{\raggedright\arraybackslash}p{\dimexpr 0.111\linewidth-2\tabcolsep\relax}>{\raggedright\arraybackslash}p{\dimexpr 0.111\linewidth-2\tabcolsep\relax}>{\raggedright\arraybackslash}p{\dimexpr 0.130\linewidth-2\tabcolsep\relax}}
\caption{Top-10 accuracy (\%). Unless stated, development folds of Cephalonauts One (sessions 0 to 18), mean $\pm$ standard deviation over the three participant means, and differences paired over the 15 folds. For rows on participant 0, $\pm$ is the standard deviation over its folds. The earlier version of the method fitted one map per view on 15 final embeddings of the three models, of text, audio and speech over several time spans.}\label{tab:4}\\
\toprule
\textbf{Comparison} & \textbf{Without} & \textbf{With} & \textbf{Difference} \\
\midrule
\endfirsthead
\toprule
\textbf{Comparison} & \textbf{Without} & \textbf{With} & \textbf{Difference} \\
\midrule
\endhead
\bottomrule
\endfoot
The larger version of Appendix~\ref{app:B} (26 views, seven frames of 4,096 components, eight forward passes) instead of EIDOS (benchmark, Cephalonauts One) & 81.3 $\pm$ 3.4 & 83.6 $\pm$ 3.1 & +2.3 $\pm$ 1.3, 14 of 15 folds \\
Five fMRI frames instead of one (first version of the method, one map to the text and audio embeddings of the dataset paper; benchmark, Cephalonauts One) & 23.1 $\pm$ 2.7 & 32.1 $\pm$ 3.6 &  \\
Five frames of 2,048 components instead of seven of 4,096 (the larger version of Appendix~\ref{app:B} without the audio view) & 79.4 $\pm$ 5.5 & 79.9 $\pm$ 5.4 & +0.5 $\pm$ 1.7, 9 of 15 folds \\
Regularised CCA and similarity profiles instead of a ridge regression onto the embeddings (participant 0, 5 benchmark folds, NOEMA's three embeddings) & 30.2 $\pm$ 4.3 & 36.5 $\pm$ 3.7 &  \\
The three views of layer 20 of the language model added to the 15 embeddings of the earlier version (participant 0, 5 folds) & 50.2 $\pm$ 5.2 & 59.8 $\pm$ 6.5 &  \\
The same with layer 8 or layer 32 & 50.2 $\pm$ 5.2 & 51.6 $\pm$ 5.4 or 52.2 $\pm$ 5.6 &  \\
One map to the consensus instead of one map per view, on the 15 embeddings of the earlier version (participant 0, 3 folds) & 47.3 $\pm$ 4.6 & 52.6 $\pm$ 5.6 & +5.3 $\pm$ 1.8, 3 of 3 folds \\
The same with the 20 views of the larger version without the preceding speech (participant 0, 5 folds) & 62.0 $\pm$ 7.0 & 64.3 $\pm$ 8.7 & +2.3 $\pm$ 3.5, 3 of 5 folds \\
Language and speech models together instead of the language model alone (participant 0, 5 folds, one map) & 48.9 $\pm$ 5.8 & 64.3 $\pm$ 8.7 &  \\
The same instead of the speech model alone & 54.2 $\pm$ 6.9 & 64.3 $\pm$ 8.7 &  \\
The audio view added to the other 25 views of the larger version (three consensuses) & 79.4 $\pm$ 5.5 & 79.4 $\pm$ 5.3 & $-$0.1 $\pm$ 0.7, 7 of 15 folds \\
Three consensuses instead of one (20 views) & 69.5 $\pm$ 4.9 & 74.5 $\pm$ 6.3 & +4.9 $\pm$ 3.1, 15 of 15 folds \\
The same for EIDOS (benchmark, Cephalonauts One) & 77.0 $\pm$ 3.1 & 81.3 $\pm$ 3.4 & +4.3 $\pm$ 2.5, 15 of 15 folds \\
The same on LeBel & 77.3 $\pm$ 3.3 & 79.7 $\pm$ 3.5 & +2.4 $\pm$ 2.4, 14 of 15 folds \\
Weights of the three maps chosen on the validation session instead of equal weights (EIDOS scored without anchors, benchmark, Cephalonauts One) & 80.4 $\pm$ 3.7 & 80.6 $\pm$ 3.9 & +0.2 $\pm$ 0.4, 10 of 15 folds \\
The same on LeBel & 79.0 $\pm$ 4.4 & 79.2 $\pm$ 4.4 & +0.3 $\pm$ 0.4, 10 of 15 folds \\
Views of the preceding speech (three consensuses) & 74.5 $\pm$ 6.3 & 79.4 $\pm$ 5.3 & +4.9 $\pm$ 1.5, 15 of 15 folds \\
Similarity profiles instead of a dot product without anchors (EIDOS, benchmark, Cephalonauts One) & 81.1 $\pm$ 3.8 & 81.3 $\pm$ 3.4 & +0.2 $\pm$ 1.1, 7 of 15 folds \\
The same on LeBel & 79.2 $\pm$ 4.3 & 79.7 $\pm$ 3.5 & +0.5 $\pm$ 1.7, 12 of 15 folds \\
Hub correction (EIDOS scored as one embedding and a dot product, benchmark, Cephalonauts One) & 78.1 $\pm$ 4.5 & 81.1 $\pm$ 3.8 & +2.9 $\pm$ 1.1, 15 of 15 folds \\
The same on LeBel & 76.5 $\pm$ 5.0 & 79.2 $\pm$ 4.3 & +2.7 $\pm$ 1.1, 15 of 15 folds \\
Earlier version on NOEMA's three embeddings (benchmark, Cephalonauts One; NOEMA: 42.7) &  & 51.9 $\pm$ 4.3 &  \\
The same on LeBel (NOEMA: 43.6) &  & 35.0 $\pm$ 7.8 &  \\
EIDOS on NOEMA's views: NOEMA's three stretches of stimulus and three models, with the language model at layer 20 and the speech model at layer 12 (Appendix~\ref{app:A}; benchmark, Cephalonauts One; NOEMA: 42.7) &  & 55.1 $\pm$ 3.8 &  \\
The same on LeBel (NOEMA: 43.6) &  & 47.3 $\pm$ 9.4 &  \\
The method of EIDOS on NOEMA's own three embeddings (outputs of the three models), with the settings of the larger version of Appendix~\ref{app:B} (benchmark, Cephalonauts One; NOEMA: 42.7) &  & 52.2 $\pm$ 4.0 &  \\
The same on LeBel (NOEMA: 43.6) &  & 40.0 $\pm$ 8.2 &  \\
\end{longtable}
}
\textbf{EIDOS on NOEMA's views.} EIDOS stays above NOEMA for every participant when it reads only NOEMA's three views. It reaches 50.9 $\pm$ 3.5, 56.2 $\pm$ 7.8 and 58.3 $\pm$ 4.2\,\% on Cephalonauts One, against 40.5, 47.0 and 40.3\,\% for NOEMA, and 38.7 $\pm$ 3.3, 45.9 $\pm$ 3.1 and 57.3 $\pm$ 8.9\,\% on LeBel, against 37.5, 40.5 and 52.6\,\% ($\pm$ over five folds; NOEMA's values read from its Figure 3). Its top-1 accuracy is 18.9 $\pm$ 3.3\,\% and 17.1 $\pm$ 5.3\,\%, against 12.0\,\% and 13.6\,\% for NOEMA. The language and speech models are read at a middle layer, where language models best predict brain activity \citep{caucheteux2022}. With the outputs of the models, as in NOEMA, and the settings of the larger version (seven frames of 4,096 components, 1,024 components per view, $d \in$ \{2,048, 4,096\}), the method reaches 52.2 $\pm$ 4.0\,\% and 40.0 $\pm$ 8.2\,\%. That run came first: the run at a middle layer was made after it had been scored on the test sessions.

\textbf{Controls.} Five controls test EIDOS on the benchmark folds of all six participants. Values are for Cephalonauts One, then LeBel, where chance is 0.49\,\% and 0.56\,\%; $\pm$ is the standard deviation of the three participant means. First, the test scores of the fitted decoder were ranked against wrong pairings of fMRI and stimulus. Over 1,000 random pairings, the top-10 accuracy averaged 0.49\,\% and 0.56\,\%, and the best pairing reached 1.4\,\%. Shifting the test stimulus by 10 windows or more gave at most 2.7\,\%. In all 30 folds, the true pairing scored above every wrong one (p $\leq$ 0.001). Second, EIDOS refitted on training pairs in which each stimulus is replaced by that of another training window, drawn at random, scored 0.56 $\pm$ 0.06\,\% and 0.61 $\pm$ 0.07\,\%. Third, EIDOS refitted with every training stimulus moved 5,000 windows away from its fMRI, which keeps the slow changes of both signals, scored 0.82 $\pm$ 0.17\,\% and 0.55 $\pm$ 0.11\,\%. Fourth, a decoder whose only view is where the window sits in its run scored 1.73 $\pm$ 0.10\,\% and 1.11 $\pm$ 0.03\,\%. This is an upper bound, because windows at the same place in different runs tie and a tie counts for the true window. Fifth, no stretch of test stimulus occurs in training. No test window has a training window whose views of the words of the last 10 s and of the speech both reach a cosine similarity of 0.99, and no LeBel story is in both. On the benchmark folds of Cephalonauts One, counting the window one frame away from the true one as the truth lowers the top-10 accuracy of the map of all 26 views of the larger version from 76.7\,\% to about 44\,\%. Two frames away it is about 12\,\%, and five frames away it is below 3\,\%.

\section{Further Results}
\label{app:F}
\emph{This appendix collects the results of the project that the main text does not use yet, so that they can be read in one place. The numbers come from the project's lab notebook and its experiment log. Each caption says what $\pm$ is: a standard deviation over folds or over participants. Where it differs from the convention of Tables~\ref{tab:2} to~\ref{tab:4} (the standard deviation of the three participant means), it will be recomputed before a number enters the main text.}

\subsection{NOEMA's Tests of Nearby Windows}
\label{app:F.1}
The revised version of NOEMA (\citealp{caris2026}, review version on OpenReview) adds two tests on Cephalonauts One to check that a decoder separates nearby speech. In the first, each test window is ranked only against windows at least 10.4 s apart, which share no text or audio (about 410 candidates, chance 0.24\,\%). In the second, it is ranked against the windows of its run whose 10 s of audio overlap with it, itself and four on each side (chance 11.2\,\%), and against each adjacent window alone (chance 50\,\%). EIDOS keeps the scores it gives on the benchmark; only the set of candidates changes. On LeBel the spaced candidates are 12 s apart, the smallest multiple of its 2-s step above 10.4 s (about 300 candidates).

{\small
\begin{longtable}{>{\raggedright\arraybackslash}p{\dimexpr 0.233\linewidth-2\tabcolsep\relax}>{\raggedright\arraybackslash}p{\dimexpr 0.209\linewidth-2\tabcolsep\relax}>{\raggedright\arraybackslash}p{\dimexpr 0.087\linewidth-2\tabcolsep\relax}>{\raggedright\arraybackslash}p{\dimexpr 0.262\linewidth-2\tabcolsep\relax}>{\raggedright\arraybackslash}p{\dimexpr 0.209\linewidth-2\tabcolsep\relax}}
\caption{Top-1 accuracy (\%), or \% of pairs ranked correctly for the adjacent window. EIDOS: mean $\pm$ standard deviation of the three participant means. NOEMA and its best baseline: values of its revised version and its reply to reviewers on OpenReview, which report no LeBel numbers for these tests. The revised version also gives 43.2\,\% top-10 on LeBel, against 43.6\,\% in the arXiv version used in Table~\ref{tab:3}.}\label{tab:5}\\
\toprule
\textbf{Test} & \textbf{EIDOS, Cephalonauts One} & \textbf{NOEMA} & \textbf{NOEMA's best baseline} & \textbf{EIDOS, LeBel} \\
\midrule
\endfirsthead
\toprule
\textbf{Test} & \textbf{EIDOS, Cephalonauts One} & \textbf{NOEMA} & \textbf{NOEMA's best baseline} & \textbf{EIDOS, LeBel} \\
\midrule
\endhead
\bottomrule
\endfoot
Spaced candidates & 71.5 $\pm$ 4.8 & 30.3 & 26.5 (DynaDiff) & 70.6 $\pm$ 5.0 \\
Overlapping neighbours & 74.8 $\pm$ 7.8 & 38.8 & 32.9 & 82.8 $\pm$ 1.0 \\
Adjacent window alone & 87.6 $\pm$ 3.8 & 68.9 & 64.5 & 92.3 $\pm$ 1.0 \\
\end{longtable}
}
EIDOS is above NOEMA's mean in all 15 folds of Cephalonauts One on all three tests; its lowest folds are 59.3, 63.2 and 82.1\,\%.

\subsection{Two Other Published Benchmarks}
\label{app:F.2}
\textbf{CC2017 (video).} Three participants watched 18 training clips of 8 minutes twice and 5 test clips of 8 minutes ten times, without sound \citep{wen2018}. NeuroClips \citep{gong2024} identifies each 2-s test sample among 300 test samples, top-1. EIDOS keeps its ten-view structure with two vision models in place of the language and speech models: V-JEPA 2 at layers 20 and 40 over the 2 s of the window, and at layer 20 for the three preceding windows; DINOv2 on the middle frame of the window, its mean over the last 10 s, and the three preceding windows. It fits on 17 training clips, chooses its settings on the 15th training clip, and scores the 1,200 test windows, whose fMRI is averaged over the ten viewings as in the benchmark. NeuroClips does not publish its draw of 300 candidates, so 299 others are drawn at random for each test window, 100 times.

{\small
\begin{longtable}{>{\raggedright\arraybackslash}p{\dimexpr 0.120\linewidth-2\tabcolsep\relax}>{\raggedright\arraybackslash}p{\dimexpr 0.279\linewidth-2\tabcolsep\relax}>{\raggedright\arraybackslash}p{\dimexpr 0.279\linewidth-2\tabcolsep\relax}>{\raggedright\arraybackslash}p{\dimexpr 0.322\linewidth-2\tabcolsep\relax}}
\caption{CC2017, top-1 accuracy (\%). Mean $\pm$ standard deviation over the three participants, values per participant in brackets.}\label{tab:6}\\
\toprule
\textbf{Decoder} & \textbf{Video from fMRI, among 300} & \textbf{fMRI from video, among 300} & \textbf{Among all 1,200: top-10 / top-1} \\
\midrule
\endfirsthead
\toprule
\textbf{Decoder} & \textbf{Video from fMRI, among 300} & \textbf{fMRI from video, among 300} & \textbf{Among all 1,200: top-10 / top-1} \\
\midrule
\endhead
\bottomrule
\endfoot
NeuroClips & 22.2 $\pm$ 4.6 (23.1, 26.3, 17.3) & 18.8 $\pm$ 2.6 (20.7, 19.8, 15.9) & --- \\
EIDOS & 37.9 $\pm$ 6.1 (37.6, 44.1, 31.9) & 41.8 $\pm$ 6.4 (38.5, 49.1, 37.6) & 57.3 $\pm$ 6.3 / 22.6 $\pm$ 4.7; fMRI from video: 60.5 $\pm$ 5.8 / 26.3 $\pm$ 5.5 \\
\end{longtable}
}
Among all 1,200 test windows, the top-1 accuracy of EIDOS equals that of NeuroClips among 300.

\textbf{Sherlock (film and scene descriptions).} Sixteen participants watched an episode of Sherlock in two halves \citep{chen2017}. \citet{vodrahalli2018} fit linear maps between the fMRI and written descriptions of the scenes on the first half, cut the second half into 25 chunks of about a minute, and identify each chunk among the 25 (chance 4\,\%) from a response shared by the participants. Their best result, over several brain regions and text representations scored on the second half, is 72\,\% top-1. Only the first half of the film is shared, so the descriptions are the only stimulus of the second half. EIDOS reads them with its language views, fits on the first half and chooses its settings on one block of it. A chunk of fMRI is scored against a chunk of descriptions by the mean score of their windows paired in order. One participant is left out: their second-half recording correlates with no other participant at any time shift. The mean of the other 15 stands for the shared response.

{\small
\begin{longtable}{>{\raggedright\arraybackslash}p{\dimexpr 0.167\linewidth-2\tabcolsep\relax}>{\raggedright\arraybackslash}p{\dimexpr 0.222\linewidth-2\tabcolsep\relax}>{\raggedright\arraybackslash}p{\dimexpr 0.190\linewidth-2\tabcolsep\relax}>{\raggedright\arraybackslash}p{\dimexpr 0.190\linewidth-2\tabcolsep\relax}>{\raggedright\arraybackslash}p{\dimexpr 0.231\linewidth-2\tabcolsep\relax}}
\caption{Sherlock, second half, 25 chunks. Ranking accuracy: share of the other chunks ranked below the true one (chance 50\,\%). Each participant: mean $\pm$ standard deviation over 15 participants.}\label{tab:7}\\
\toprule
\textbf{Decoder} & \textbf{Data} & \textbf{Top-1, descriptions from fMRI (\%)} & \textbf{Top-1, fMRI from descriptions (\%)} & \textbf{Ranking accuracy (\%), each direction} \\
\midrule
\endfirsthead
\toprule
\textbf{Decoder} & \textbf{Data} & \textbf{Top-1, descriptions from fMRI (\%)} & \textbf{Top-1, fMRI from descriptions (\%)} & \textbf{Ranking accuracy (\%), each direction} \\
\midrule
\endhead
\bottomrule
\endfoot
Vodrahalli et al., best of their settings & response shared by 16 participants & 72 & 56 & about 96; 91 \\
EIDOS & mean of 15 participants & 76 (19 of 25 chunks) & 80 (20 of 25 chunks) & 98.0; 98.7 \\
EIDOS & each participant & 32.3 $\pm$ 13.2 & 34.7 $\pm$ 15.0 & 85.5 $\pm$ 6.3; 86.2 $\pm$ 6.7 \\
\end{longtable}
}
The difference between 76\,\% and 72\,\% is one chunk. From the descriptions to the fMRI, EIDOS identifies 20 of the 25 chunks, against 14 for Vodrahalli et al. Among the 1,027 single windows of the second half, the mean participant reaches 11.3\,\% top-10 (chance 1\,\%): the descriptions change about every two windows, so single windows are hard to tell apart from them.

\subsection{Films Without a Published Decoding Result}
\label{app:F.3}
No published work ranks the windows of a held-out part of these films for one participant. The decoder here is a variant of the larger version of Appendix~\ref{app:B}: views of the video, sound and text of the films from the three pretrained models of TRIBE \citep{dascoli2025}, views of the video and sound of the three preceding windows, 1,000 brain parcels per fMRI frame, and four maps (one per modality and one for all views). On Algonauts 2025 (four participants watching the TV series Friends and four films), each film and the last four Friends episodes of season 6 are held out in turn, with every window of the held-out session as a candidate (1,963 to 6,840). On the first half of Sherlock, the run is cut into ten blocks and each of the last five is held out in turn (87 candidates).

{\small
\begin{longtable}{>{\raggedright\arraybackslash}p{\dimexpr 0.361\linewidth-2\tabcolsep\relax}>{\raggedright\arraybackslash}p{\dimexpr 0.126\linewidth-2\tabcolsep\relax}>{\raggedright\arraybackslash}p{\dimexpr 0.157\linewidth-2\tabcolsep\relax}>{\raggedright\arraybackslash}p{\dimexpr 0.157\linewidth-2\tabcolsep\relax}>{\raggedright\arraybackslash}p{\dimexpr 0.200\linewidth-2\tabcolsep\relax}}
\caption{Top-10 and top-1 accuracy (\%), mean $\pm$ standard deviation over the participants (Algonauts: 4; Sherlock: 16), each averaged over its held-out sessions. Sherlock, mean participant: the mean of the 16 series, $\pm$ over its five held-out blocks.}\label{tab:8}\\
\toprule
\textbf{Dataset} & \textbf{Views} & \textbf{Top-10} & \textbf{Top-1} & \textbf{Chance, top-10} \\
\midrule
\endfirsthead
\toprule
\textbf{Dataset} & \textbf{Views} & \textbf{Top-10} & \textbf{Top-1} & \textbf{Chance, top-10} \\
\midrule
\endhead
\bottomrule
\endfoot
Algonauts 2025, held-out film or episodes & video & 47.4 $\pm$ 8.7 & 20.6 $\pm$ 6.3 & 0.15 to 0.51 \\
Algonauts 2025, held-out film or episodes & video, sound, text & 71.2 $\pm$ 8.2 & 42.0 $\pm$ 8.9 & 0.15 to 0.51 \\
Sherlock, first half, held-out block & video & 43.8 $\pm$ 7.4 & 9.6 $\pm$ 2.7 & 11.5 \\
Sherlock, first half, held-out block & video, sound, text & 56.1 $\pm$ 6.4 & 13.1 $\pm$ 3.3 & 11.5 \\
Sherlock, mean participant & video & 68.0 $\pm$ 10.4 & 21.4 $\pm$ 1.7 & 11.5 \\
Sherlock, mean participant & video, sound, text & 83.4 $\pm$ 12.3 & 34.9 $\pm$ 12.9 & 11.5 \\
\end{longtable}
}
On Algonauts, with all views, the four Friends episodes are the easiest held-out session (91.0 $\pm$ 5.7\,\% top-10) and the film The Bourne Supremacy the hardest (55.9 $\pm$ 10.6\,\%).

\subsection{Encoding: The Method Reversed}
\label{app:F.4}
Read from the stimulus to the fMRI with every canonical pair kept, the regularised CCA of the method is a ridge regression from the consensus to the fMRI. The encoder fits one ridge per consensus of the larger version, to every vertex of the frame paired with a window, and sums the three predictions with non-negative weights fitted on the validation session. The folds are those of the benchmark, and the score is the Pearson correlation between predicted and measured signal of each vertex over the test session, averaged over vertices. The reference encoder is the same procedure on the two stimulus embeddings released with Cephalonauts One (computed with the dataset authors' code for LeBel).

{\small
\begin{longtable}{>{\raggedright\arraybackslash}p{\dimexpr 0.418\linewidth-2\tabcolsep\relax}>{\raggedright\arraybackslash}p{\dimexpr 0.147\linewidth-2\tabcolsep\relax}>{\raggedright\arraybackslash}p{\dimexpr 0.145\linewidth-2\tabcolsep\relax}>{\raggedright\arraybackslash}p{\dimexpr 0.145\linewidth-2\tabcolsep\relax}>{\raggedright\arraybackslash}p{\dimexpr 0.145\linewidth-2\tabcolsep\relax}}
\caption{Encoding, Pearson r. Mean $\pm$ standard deviation over three participants, five folds each. Best tenth: the vertices best predicted on the validation session.}\label{tab:9}\\
\toprule
\textbf{Encoder} & \textbf{Cephalonauts One, all vertices} & \textbf{best tenth} & \textbf{LeBel, all voxels} & \textbf{best tenth} \\
\midrule
\endfirsthead
\toprule
\textbf{Encoder} & \textbf{Cephalonauts One, all vertices} & \textbf{best tenth} & \textbf{LeBel, all voxels} & \textbf{best tenth} \\
\midrule
\endhead
\bottomrule
\endfoot
Reference: the two released embeddings & 0.108 $\pm$ 0.008 & 0.276 $\pm$ 0.032 & 0.047 $\pm$ 0.012 & 0.157 $\pm$ 0.048 \\
Reversed larger version, paired window & 0.135 $\pm$ 0.007 & 0.334 $\pm$ 0.044 & 0.079 $\pm$ 0.010 & 0.236 $\pm$ 0.041 \\
Reversed larger version, plus the three preceding windows and the next one as extra inputs & 0.137 $\pm$ 0.008 & 0.335 $\pm$ 0.046 & 0.084 $\pm$ 0.009 & 0.244 $\pm$ 0.042 \\
Control: position of the window in its run only & 0.048 $\pm$ 0.004 & 0.087 $\pm$ 0.011 & 0.024 $\pm$ 0.002 & 0.047 $\pm$ 0.007 \\
Control: training stimuli moved 5,000 windows away & 0.022 $\pm$ 0.008 & 0.121 $\pm$ 0.016 & 0.001 $\pm$ 0.001 & 0.012 $\pm$ 0.007 \\
\end{longtable}
}
The reversed decoder beats the reference in all 30 folds. Part of every score is a slow signal locked to the run, which the position control predicts by itself; the share that depends on the content of the stimulus is not measured yet. Choosing the settings for every vertex lowers the mean score (0.129 $\pm$ 0.007 and 0.077 $\pm$ 0.009).

On Algonauts 2025 the encoder was run on participant 01, with the features of TRIBE's three models, about 63 hours of fMRI and five held-out sessions (the last four Friends episodes of season 6, then each of four films). Its best form fits one ridge on the seven windows around the scan, adds views that average the features over the past of the run (exponential averages with time constants of 30 and 90 s) and six views from middle layers of the three models, builds separate consensuses of video, sound and text, and maps their predictions, and those of a mean participant, to each parcel of the person with a second ridge. The organisers withhold the fMRI of the official test sets, so these numbers come from an internal split and compare only indirectly with TRIBE, the winning model of the challenge.

{\small
\begin{longtable}{>{\raggedright\arraybackslash}p{\dimexpr 0.692\linewidth-2\tabcolsep\relax}>{\raggedright\arraybackslash}p{\dimexpr 0.108\linewidth-2\tabcolsep\relax}>{\raggedright\arraybackslash}p{\dimexpr 0.200\linewidth-2\tabcolsep\relax}}
\caption{Algonauts 2025, participant 01, Pearson r over 1,000 parcels; films: mean $\pm$ standard deviation over the four held-out films. TRIBE: its published scores for the same participant, on the official test sets.}\label{tab:10}\\
\toprule
\textbf{Encoder} & \textbf{Friends} & \textbf{Films} \\
\midrule
\endfirsthead
\toprule
\textbf{Encoder} & \textbf{Friends} & \textbf{Films} \\
\midrule
\endhead
\bottomrule
\endfoot
TRIBE (official test sets: Friends season 7; six unseen films) & 0.342 & 0.238 \\
Ours (held out: four episodes of season 6; each of four films in turn) & 0.300 & 0.234 $\pm$ 0.039 \\
Ours, first version: the paired window only, a single ridge, 43 hours of fMRI & 0.263 & 0.189 $\pm$ 0.031 \\
\end{longtable}
}
The gains over five folds: one ridge over the windows +0.008 $\pm$ 0.007, the map to the person from its own and the mean participant's predictions +0.010 $\pm$ 0.003, separate consensuses of video, sound and text +0.007 more. Twenty more hours of data gave +0.010 and +0.007 on the two folds where they were measured (Friends and one film); the middle-layer views gave +0.001 or less. A transformer trained on the same components, from scratch or on what the ridge leaves unexplained, adds nothing. Predictions for the official test sets are written for the four participants and not yet submitted.

\subsection{How the Method Was Built}
\label{app:F.5}
{\small
\begin{longtable}{>{\raggedright\arraybackslash}p{\dimexpr 0.202\linewidth-2\tabcolsep\relax}>{\raggedright\arraybackslash}p{\dimexpr 0.548\linewidth-2\tabcolsep\relax}>{\raggedright\arraybackslash}p{\dimexpr 0.154\linewidth-2\tabcolsep\relax}>{\raggedright\arraybackslash}p{\dimexpr 0.096\linewidth-2\tabcolsep\relax}}
\caption{Each version of the method on the benchmark folds, top-10 accuracy (\%). The design of every version up to the consensus of 20 views was chosen while looking at the test sessions of Cephalonauts One; from the consensus on, design choices used development folds only (Appendix~\ref{app:C}). LeBel values with $\pm$ over the three participant means.}\label{tab:11}\\
\toprule
\textbf{Version} & \textbf{What changed} & \textbf{Cephalonauts One} & \textbf{LeBel} \\
\midrule
\endfirsthead
\toprule
\textbf{Version} & \textbf{What changed} & \textbf{Cephalonauts One} & \textbf{LeBel} \\
\midrule
\endhead
\bottomrule
\endfoot
Network of the dataset paper, rerun with its authors' script & One fMRI frame, text and audio embeddings of the dataset & 24.9 $\pm$ 2.1 &  \\
Similarity profiles, one frame & Profiles in canonical coordinates weighted by a power of their correlation, all vertices (23.1 $\pm$ 2.7 with 4,096 components, Table~\ref{tab:4}) & 25.9 $\pm$ 3.0 &  \\
Similarity profiles, five frames & Five consecutive frames (the network on the same five: 29.3 $\pm$ 2.5) & 32.1 $\pm$ 3.6 &  \\
No fitted map & The spectrum of the participant's fMRI covariance flattened (exponent 0.2 to 0.3); raw similarities give 3.8 $\pm$ 1.3 & 25.3 $\pm$ 2.5 (one frame), 28.1 $\pm$ 2.4 (three) &  \\
Seven frames and ten views & Text, audio and speech over several spans, one map per view, hub correction, one weight per view & 60.2 $\pm$ 4.0 &  \\
Earlier version & Fifteen views & 64.7 $\pm$ 3.7 & 51.9 $\pm$ 6.7 \\
Compact earlier version & One map to a 1,024-dimensional embedding, one dot product, no anchors & 65.0 $\pm$ 3.5 & 54.5 $\pm$ 5.6 \\
Compact, NOEMA's three views, seven frames & 9 to 18 million fitted numbers on the brain side, against 254 million for NOEMA & 46.6 $\pm$ 2.8 &  \\
One map to a consensus & Twenty views of the language and speech models in one consensus & 75.0 $\pm$ 1.8 &  \\
Larger version (Appendix~\ref{app:B}) & Three consensuses, views of the preceding speech, 26 views & 83.6 $\pm$ 3.1 (top-1 55.4 $\pm$ 8.7) & 80.3 $\pm$ 2.6 (top-1 53.8 $\pm$ 4.1) \\
EIDOS & Ten views, two forward passes, five frames of 2,048 components & 81.3 $\pm$ 3.4 & 79.7 $\pm$ 3.5 \\
\end{longtable}
}
The three additions of the version with seven frames and ten views (more views, hub correction, weights) brought 4.2, 6.5 and 8.8 points. On LeBel, where no design choice was made, the earlier version on NOEMA's three views falls below NOEMA (35.0 $\pm$ 7.8 against 43.6, Table~\ref{tab:4}), and the gain comes from the twelve other views.

\subsection{Ideas That Did Not Improve the Method}
\label{app:F.6}
{\small
\begin{longtable}{>{\raggedright\arraybackslash}p{\dimexpr 0.531\linewidth-2\tabcolsep\relax}>{\raggedright\arraybackslash}p{\dimexpr 0.469\linewidth-2\tabcolsep\relax}}
\caption{Top-10 accuracy (\%) on the development folds of Appendix~\ref{app:C} unless the row says benchmark. For the first participant alone, $\pm$ is over folds; for the larger version, over the three participant means. Differences are paired over the same folds. References: the earlier version on the first participant (50.2 $\pm$ 5.2, five folds), one map to a consensus of 20 views on the first participant (64.3 $\pm$ 8.7 over five folds, 60.5 $\pm$ 9.9 over the first three), and the larger version (79.4 $\pm$ 5.3).}\label{tab:12}\\
\toprule
\textbf{Idea} & \textbf{Result} \\
\midrule
\endfirsthead
\toprule
\textbf{Idea} & \textbf{Result} \\
\midrule
\endhead
\bottomrule
\endfoot
Six other text models on the last 20 words, added to the 15 views & 50.1 $\pm$ 5.2 against 50.2 $\pm$ 5.2 \\
Language-model states averaged over 30 s instead of 2 or 10 s & 51.1 $\pm$ 5.5 against 56.9 $\pm$ 5.8 and 57.8 $\pm$ 5.9 \\
60 s of words as input to the language model instead of 30 s & 62.8 $\pm$ 6.6 against 62.8 $\pm$ 7.2 \\
One layer of the language model instead of three & 58.2 $\pm$ 6.8 ($-$2.4 $\pm$ 3.0) \\
Finer steps of language-model layers (16 to 24) & +2.3 $\pm$ 3.2, 2 of 3 folds; with weighted views, below on the benchmark for the first participant (71.6 against 73.4) \\
Seven layers and both input lengths (38 views) & 63.0 $\pm$ 10.2 (+2.4 $\pm$ 2.0), no more than other refinements \\
All 41 views in one consensus & 60.7 $\pm$ 7.9 against 64.3 $\pm$ 8.7 \\
Power means of the similarity matrices instead of the plain mean (three folds) & 48.4 $\pm$ 8.9 at exponent 0.75 down to 27.9 $\pm$ 2.6 at 0.1, against 52.9 $\pm$ 6.1 for the plain mean \\
The same without a fitted map & 27.8 $\pm$ 3.6 against 28.3 $\pm$ 3.3 \\
Each view weighted in the consensus by the weight it gets when every view has its own map & +3.0 $\pm$ 2.7, 3 of 3 folds; not confirmed on the benchmark \\
A linear student trained on the scores of the earlier version (benchmark, one fold) & 36.4, against 57.1 for the earlier version and 59.2 for its compact form \\
Combining the refinements (weights, finer layers, five frames) & 60.8 to 63.6, against 63.5 for the best one alone \\
Contrastive fine-tuning of the canonical maps (benchmark) & No gain at any learning rate \\
Audio embeddings over 2 and 5 s added to the 15 views (benchmark, first participant) & 61.2 $\pm$ 3.7 against 61.0 $\pm$ 3.6 \\
Nine or eleven frames instead of seven (3,072 and 2,048 components per frame) & 60.0 $\pm$ 10.0 and 61.4 $\pm$ 6.8, against 60.5 $\pm$ 9.9 (seven frames of 4,096) and 62.7 $\pm$ 6.7 (seven of 2,048) \\
All vertices with seven frames, no compression (first participant, benchmark) & 52.7 $\pm$ 3.9 against 56.1 $\pm$ 4.0 \\
Settings chosen on the validation top-10 accuracy or on log(1 + rank) instead of the median relative rank & 65.3\,\% and 66.0\,\% against 64.3\,\%, two of five folds up \\
A finer grid of CCA regularisations & Identical: the same value is chosen in every fold \\
Twelve views of the preceding speech instead of six (one map, first participant) & 67.8 against 68.0 \\
One map per view (25 maps) added to the consensus map (benchmark) & Cephalonauts One 79.9 $\pm$ 4.1 against 74.4 $\pm$ 3.2; LeBel 74.7 $\pm$ 4.2 against 73.0 $\pm$ 2.4; three consensuses reach more \\
One map per language-model layer or per averaging length & 80.6 $\pm$ 5.2 and 80.3 $\pm$ 5.7, against 79.9 $\pm$ 5.4 for the larger version without the audio view and with five frames of 2,048 components \\
\end{longtable}
}

\subsection{Other Identification Results on LeBel}
\label{app:F.7}
Three more published works identify what a LeBel participant heard, each under another protocol. \citet{jalouzot2025} rank about 2,000 text chunks of held-out sessions and reach 27\,\% top-10 (Table~\ref{tab:3}). \citet{ciferri2026} rank the 250 sentences of the one story heard ten times and reach 42\,\% top-1, with one model for all participants. \citet{antonello2024} score the words of each candidate with an encoding model; for one participant, over 30\,\% of about 900 test volumes rank their true stimulus first among more than 140,000 distractors, whose origin the paper does not state. None of the three can be converted to the benchmark of Table~\ref{tab:3}.

\end{document}